\documentclass[preprint,3p,12pt]{elsarticle}

\usepackage{layout}
\usepackage{amsmath,amssymb,amsfonts}
\usepackage{algorithmic}
\usepackage{graphicx}
\usepackage{xcolor}
\usepackage{textcomp}
\usepackage{booktabs}
\usepackage{caption}
\usepackage{comment}
\usepackage{lineno}
\usepackage{float}
\usepackage{multirow}
\usepackage{makecell}
\usepackage{pdflscape}
\usepackage{microtype}
\usepackage{xurl}
\usepackage[acronym]{glossaries}
\usepackage{subcaption}
\usepackage{geometry}
\usepackage[table]{xcolor}
\usepackage{xcolor}
\usepackage[most]{tcolorbox}
\usepackage{placeins} 
\usepackage{float}   
\usepackage{hyperref}

\def\tsc#1{\csdef{#1}{\textsc{\lowercase{#1}}\xspace}}
\tsc{WGM}
\tsc{QE}
\tsc{EP}
\tsc{PMS}
\tsc{BEC}
\tsc{DE}

\begin{document}
\title{FOLIA: A Vision–Language Foundation Model for Plant Disease Image Analysis}

\author[aff1,fn2]{Khang Nguyen Quoc\corref{cor1}}
\cormark[1]
\ead{khangnq@korea.ac.kr}
\affiliation[aff1]{organization={School of Electrical Engineering, Korea University},
            city={Seoul},
            postcode={02841},
            country={South Korea}}

\author[aff2,fn2]{Trang V. Nguyen}
\ead{tvn524@my.utexas.edu}

\affiliation[aff2]{organization={Department of Integrative Biology, The University of Texas at Austin},
                city={Austin},
                postcode={TX 78712},
                country={USA}}

\author[aff3]{Luyl-Da Quach}
\ead{luyldaquach@gmail.com}

\affiliation[aff3]{organization={Department of Information Technology, FPT University},
                city={Cantho city},
                postcode={CT 90000},
                country={Vietnam}}

\author[aff4]{David Harwath}
\ead{david.harwath@austin.utexas.edu}

\affiliation[aff4]{organization={Department of Computer Science, The University of Texas at Austin},
                city={Austin},
                postcode={TX 78712},
                country={USA}}

\author[aff2]{Phuong D. Dao\corref{cor1}}
\cormark[1]
\ead{phuong.dao@austin.utexas.edu}

\cortext[cor1]{Corresponding authors: \href{mailto:khangnq@korea.ac.kr}{khangnq@korea.ac.kr} (K. Nguyen Quoc), \href{mailto:phuong.dao@austin.utexas.edu}{phuong.dao@austin.utexas.edu} (P. D. Dao)}
\fntext[fn2]{Equal contributions.}

\begin{abstract}
Plant disease diagnosis from leaf images is limited by visual ambiguity, as distinct pathogens often produce near-identical symptoms that single-task vision models cannot resolve. Multimodal vision-language models offer a path forward, but progress remains constrained by scarce annotated datasets and architectures that treat classification, detection, and reasoning as separate problems.
In this study, we developed FOLIA (FOundation model for pLant disease Image Analysis), a vision–language foundation model based on a Multimodal Mixture-of-Experts Transformer with Sigmoid-Based Contrastive Learning, designed to leverage large-scale plant pathological image and text data for plant disease detection and management. 
FOLIA was pretrained on the LeafMD dataset of 268,759 plant leaf images spanning 39 crops and 195 disease and healthy classes, each paired with a plant-pathology text description, using a soft-target sigmoid loss. 
With minimal or no further fine-tuning, FOLIA was evaluated in 19 settings across 12 independent benchmark datasets, spanning zero-shot multimodal retrieval, few-shot image classification, visual question answering, and object detection, and achieved the best performance in 16 of them. 
By effectively combining complementary information from plant leaf images and detailed symptom descriptions, FOLIA offers a promising tool for improving diagnostic accuracy and providing deeper insights into disease pathology to support more effective plant disease management.
\end{abstract}

\begin{graphicalabstract}
\includegraphics[width=1\linewidth]{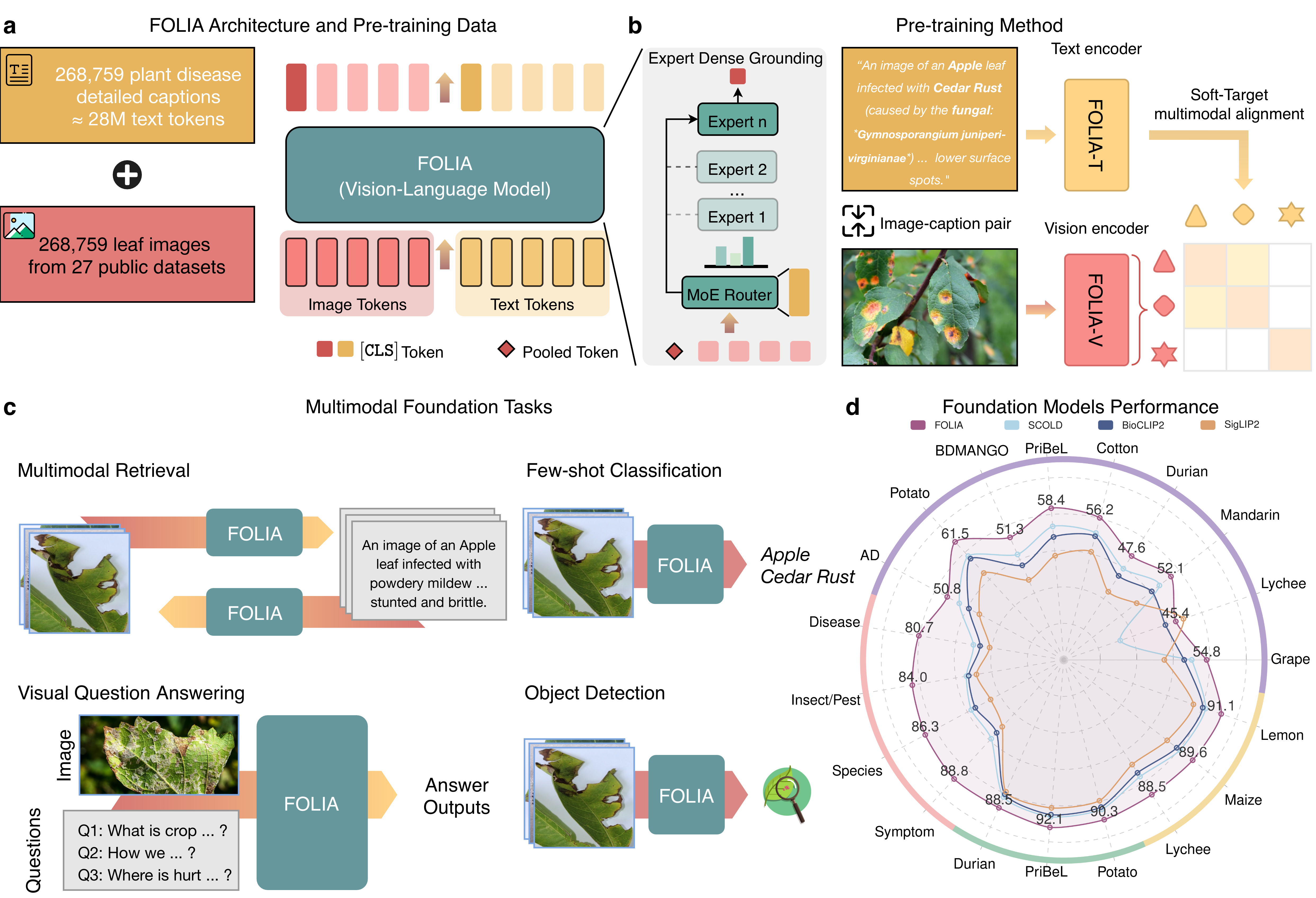}
\end{graphicalabstract}

\begin{highlights}
\item Introduce FOLIA, a vision--language foundation model for plant disease image analysis.
\item Develop a Multimodal Mixture-of-Experts Transformer with Sigmoid-based Contrastive Learning.
\item Pretrain FOLIA on 268,759 plant images spanning 39 crops and 195 disease and healthy classes with a soft-target sigmoid loss.
\item Achieve the best results in 16 of 19 evaluation settings across 12 benchmarks.
\item Demonstrate a multimodal approach to improve diagnostic accuracy in plant disease management.
\end{highlights}


\maketitle
\setlength{\parskip}{6pt}
\section{Introduction}
\label{sec:intro}


Plant disease diagnosis through visible foliar symptoms has relied on traditional machine learning and deep learning vision models. These models have evolved from early Support Vector Machine and Random Forest classifiers using hand-crafted image features \cite{Leelavathi2025, Javidan2024, KumarSahu2023}, to Convolutional Neural Network (CNN) architectures such as ResNet \cite{Ahmed2023, Gopalan2025}, VGG \cite{Paymode2022}, and MobileNet \cite{Pal2025}, and more recently Vision Transformers \cite{Borhani2022, Meng2025, Hemalatha2024}. Despite these advances, most were trained as single-task classifiers over a fixed set of disease labels. Within this constrained setting, however, their capabilities have become increasingly sophisticated: modern explainability techniques can reveal complex visual patterns and highlight the exact lesion regions driving each prediction, giving farmers clear, visual reasoning behind a diagnosis rather than an opaque label, while achieving high classification accuracy \cite{7447, Lee2026, Shakeel2025, 2447191}. However, these models remain constrained by their single-task, unimodal design, limiting diagnosis to the information extracted from a single image. Yet, visual symptoms alone are often ambiguous \cite{Das2025} — distinct pathogens can produce near-identical foliar signs. For example, bacterial spot and early fungal blight can both create necrotic, brown-black lesions. Confusing the two can lead to ineffective or even harmful treatment, allowing the pathogen to persist and spread unchecked. Such cases expose an inherent ceiling: no degree of architectural refinement can resolve ambiguity that the image alone does not contain \cite{Zhou2024}. In such cases, what the model needs is not a better decision boundary but semantic content that surface-level visual features cannot convey.

This is the gap that recent multimodal datasets seek to address. Textual descriptions \cite{Wei2024, Nguyen2026, Wu2026} provide symptom semantics that lesion appearance alone cannot capture. Diagnostic prompts \cite{Liu2024, Wei2024_1} structure the model's reasoning through competing hypotheses, and metadata such as location, humidity, or season \cite{leafnet, Vlez2024} adds environmental context needed to rule out pathogens inconsistent with the observed conditions. Diagnosis therefore becomes more reliable, but each added modality also introduces new costs in annotation, data collection, and model complexity.

The single-task design of traditional models imposes a resource burden that scales linearly with the number of diagnostic tasks. This is because each classifier is trained on a closed, disease-specific label set, and most published models treat disease identification as an isolated prediction problem, overlooking the shared visual and semantic structure across species and pathogens that a unified representation could exploit \cite{Yao2024}. Adapting such a model to a new crop, pathogen, or auxiliary task, such as severity grading or co-occurring disease detection, requires curating a new dataset, retraining from scratch, and maintaining a separate deployed model, with little capacity for transferring knowledge across tasks. Given the hundreds of crop–disease combinations relevant to global agriculture, this cost compounds rapidly, making a one-model-per-task paradigm increasingly impractical at scale. To handle multimodal data more effectively, the field has increasingly shifted from traditional single-task models toward foundation models, which can be trained at scale on more diverse data and adapted to a broad range of downstream tasks \cite{Bommasani2021}. Foundation models span a range of modalities, from vision-only models such as DINO \cite{Dino}, to language-only models such as GPT \cite{GPT} and LLaMA \cite{LLama}, to vision-language models such as CLIP \cite{clip} and SigLIP \cite{Zhai}, which jointly represent images and texts. These models can generalize well with minimal supervision through few-shot or zero-shot learning \cite{Woerner2024}, reduce the cost of data labeling \cite{Ye2024}, integrate multiple modalities with strong performance \cite{Sapkota2025}, generalize well across domains \cite{scold}, and support a broad range of predictive tasks \cite{Aworka2022}. This shift has prompted a new strategy: rather than training and maintaining numerous task-specific models, organizations increasingly invest in a single robust foundation model that can be efficiently adapted to diverse downstream applications.

Vision-language models have recently emerged as a promising method for plant disease diagnosis, given their ability to integrate both visual and textual information. These models fall into two broad groups: contrastive vision-language models, such as CLIP and SigLIP, which use contrastive learning to map images and text into a shared embedding space; and multimodal large language models (MLLMs), which couple a vision encoder with a large language model to generate free-form text. In precision agriculture, both single-task and multimodal models built on traditional contrastive learning have shown early success, yet two key limitations remain. The first limitation concerns domain knowledge. Models such as CLIP and SigLIP are pretrained on general image--text pairs collected broadly from online sources \cite{clip, Zhai} — CLIP, for example, was trained on 400 million such pairs — rather than data curated by agricultural or plant pathology experts. These data teach the model surface-level visual--textual associations rather than the deep biological knowledge underlying plant diseases, such as the multi-layered relationships involving nutrition, rhizosphere interactions, immune response, and disease resistance. As a result, these models remain largely "blind" to this knowledge, unable to reliably connect such biological context to the phenotypic symptoms (e.g., necrosis, wilting) observed in real-world images \cite{Kang2023, Molina2024}. The second limitation concerns data quality. Contrastive learning, few-shot learning, and hybrid CNN-Transformer architectures require large volumes of paired image--text data to align their embedding spaces. In practice, however, textual descriptions are often vague, incomplete, or inconsistent, while field images contain substantial visual noise — a challenge common across deep learning models more broadly. Together, these issues cause embedding misalignment and hinder fine-grained identification of disease lesions \cite{Upadhyay2025, Shoaib2023}.

Our previous work, SCOLD (Soft-target COntrastive learning for Leaf Disease identification)~\cite{scold}, took a first step toward addressing these two limitations within the contrastive paradigm. SCOLD is a vision-language foundation model with 171M parameters (a Swin-T image encoder and a RoBERTa text encoder). It was pretrained on approximately 130,000 image--text pairs from the LeafNet dataset~\cite{leafnet}, which contains more than 186,000 plant leaf images paired with symptom descriptions, covering 22 crops and 97 classes. Instead of treating every non-matching caption in a batch as an equally wrong answer, SCOLD uses contextual soft targets that smooth the contrastive labels, reducing overconfidence when different diseases share similar descriptions. With this domain-specific pretraining, SCOLD outperformed general-purpose models such as OpenAI-CLIP, SigLIP2, BioCLIP, LLaVA-1.5, and Qwen-VL-2.5 on zero-shot and few-shot classification and image--text retrieval with minimal or no fine-tuning~\cite{scold}. However, SCOLD aligns each image with its caption only through a single global embedding, so individual symptom descriptions are never tied to the image regions where they appear. This limits its ability to localize lesions and to reason about specific symptoms, and its pretraining corpus covers a narrower range of crops, diseases, and regions than is needed for deployment of more robust models. SCOLD therefore serves as the direct predecessor of, and primary baseline for, the model proposed in this study.

The second category of vision-language models, MLLMs trained for multi-task learning, faces a different limitation: no existing model integrates disease classification, lesion detection, and diagnostic reasoning within a single architecture. Prior work addresses these tasks only in isolation. Multi-task segmentation models lack the dynamic attention needed to support fine-grained lesion detection \cite{Goncalves2023, Liu2025}. Early Visual Question Answering (VQA) systems handle only classification, without linking lesion detection to disease reasoning \cite{Huang2026, Shoaib2023}. Other multi-task models track mechanical and morphological plant parameters but fall short of disease diagnosis itself \cite{Ma2025}. Even approaches that combine multiple modalities, such as CNN-LSTM architectures fused with classification heads, achieve multimodality without true task integration. Despite growing efforts to combine these tasks, no study has yet demonstrated a single multimodal model capable of effectively performing these tasks together.

Taken together, there is a need for a model that unites deep, domain-specific biological knowledge with genuine multi-task integration, a combination that neither contrastive learning-based vision-language models (e.g., CLIP, SigLIP, and SCOLD) nor existing MLLMs have achieved for plant disease diagnosis. We address this gap by introducing FOLIA, a vision-language foundation model built on a large-scale plant disease image and text dataset. FOLIA combines a Multimodal Mixture-of-Experts (MoE) Transformer with sigmoid-based contrastive learning, allowing the model to map localized phenotypic manifestations, such as lesion shape, color, and distribution, to precise clinical descriptions even under complex real-world field conditions. This architecture directly targets the two failure modes identified above: the MoE structure supports the fine-grained, context-dependent feature discrimination that prior multi-task models lacked, while the sigmoid loss anchors the model's visual representations to expert-verified pathological text rather than to the generic web captions that leave contrastive models biologically uninformed. To instill this grounding at scale, FOLIA is pretrained on LeafMD~\cite{Nguyen2026}, a multiregional dataset of 268,759 plant images spanning 39 crops and 195 disease and healthy classes that was extended from our earlier LeafNet dataset~\cite{leafnet}. Each image is paired with plant pathology-specific text, and the two modalities are aligned through a soft-target sigmoid objective that builds on SCOLD~\cite{scold}.

Overall, the main contributions of this study are as follows.

\begin{itemize}
\item Introduce FOLIA, a vision–language foundation model that, to our knowledge, is among the first to integrate disease understanding, fine-grained lesion detection, and diagnostic reasoning within a unified plant pathology framework, moving beyond the single-task, single-modality paradigm that has constrained prior work.
\item Design an expert dense grounding (EDG) architecture, a mixture-of-experts router trained with sigmoid-based contrastive learning, which routes visually ambiguous symptoms to expert-verified pathological knowledge rather than relying on visual similarity alone, directly addressing the diagnostic ambiguity that limits purely contrastive approaches.
\item Pretrain FOLIA on LeafMD~\cite{Nguyen2026}, one of the largest expert-curated plant pathology image--text corpora to date, comprising 268,759 leaf images across 39 crops and 195 disease and healthy classes paired with pathology-specific text, and show how this corpus can be leveraged through a soft-target sigmoid objective to develop and evaluate foundation models for plant disease analysis and diagnosis.
\item Evaluate the performance of FOLIA in 19 settings, spanning four tasks and 12 agricultural benchmark datasets, with minimal or no fine-tuning, establishing strong zero- and few-shot generalization as a practical baseline for real-world deployment.
\end{itemize}

\section{Materials and Methods}
\subsection{FOLIA Architecture}
\label{sec:architecture}

\begin{figure}[!htbp]
    \centering
    \includegraphics[width=1\linewidth]{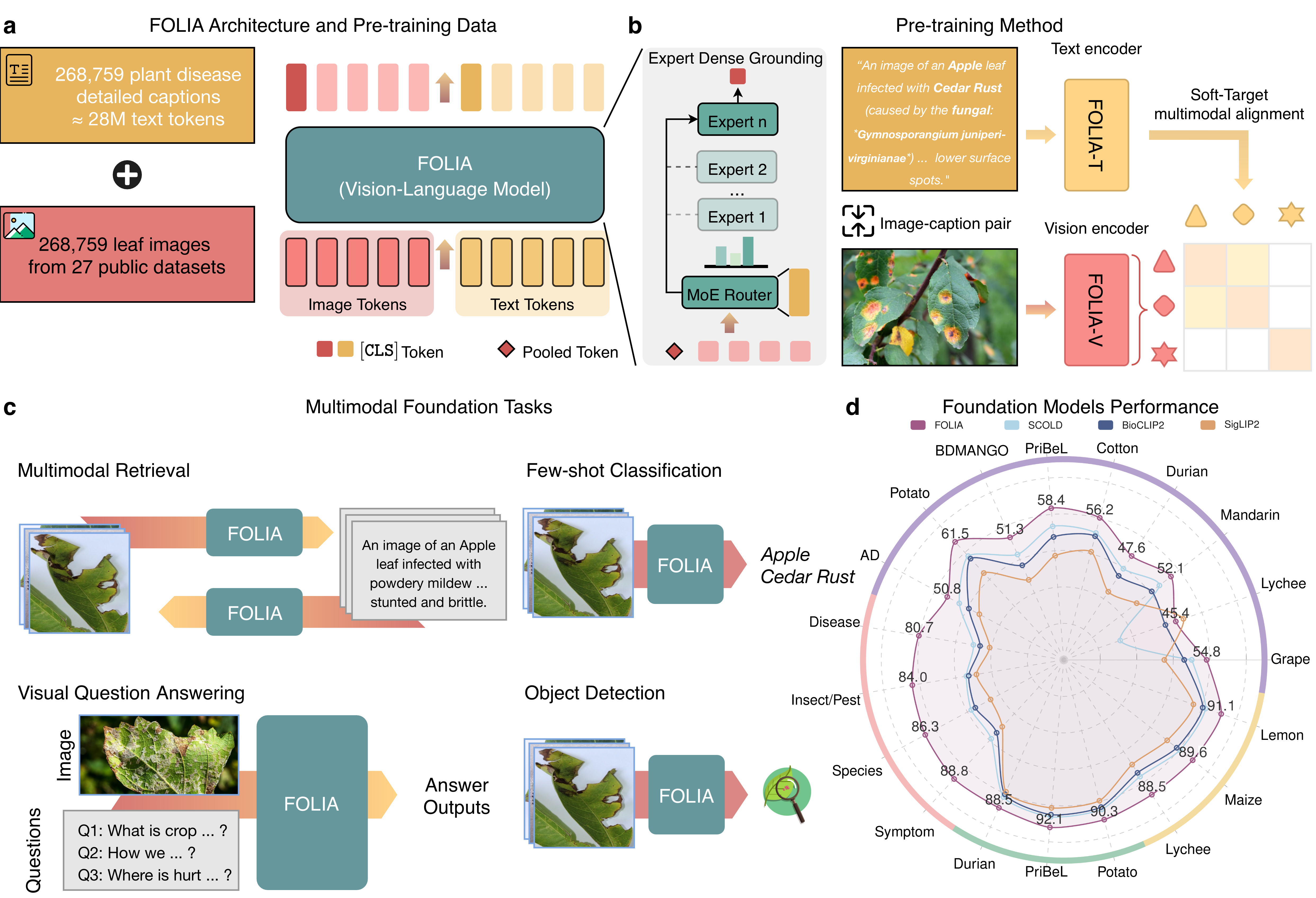}
    \caption{\textbf{Architecture, pretraining strategy, and comprehensive evaluation of the FOLIA foundation model.} 
    \textbf{a}, Overview of the model architecture and pretraining corpus. FOLIA is a vision-language model pretrained on a large-scale agricultural dataset comprising 268,759 image--text pairs, encompassing 39 crop species and 195 disease or healthy classes. The accompanying text corpus contains approximately 28 million tokens of detailed diagnostic symptom captions (BioGPT tokenizer; about 109 tokens per caption).
    \textbf{b}, The pretraining methodology. The framework utilizes a soft-target multimodal alignment strategy for global semantic matching, followed by an Expert Dense Grounding module. This module features a Mixture-of-Experts router that dynamically aligns highly localized visual anomalies (e.g., necrotic spots) with specific text descriptors. 
    \textbf{c}, The four primary multimodal foundation tasks utilized for downstream evaluation: zero-shot Multimodal Retrieval, Few-shot Classification, Visual Question Answering, and Object Detection. 
    \textbf{d}, Radar chart detailing the performance comparison of FOLIA against three baseline vision-language models (SCOLD, BioCLIP2, and SigLIP2) in 19 evaluation settings drawn from the 12 benchmark datasets: the nine retrieval datasets, the four AgMMU question categories, the three detection datasets, and the three few-shot datasets (32 labeled samples per class). The outer boundary rings demarcate the tasks: Multimodal Retrieval (purple), VQA (pink), Object Detection (green), and Few-Shot Classification (yellow). FOLIA's profile is outermost in 18 of the 19 settings; the exception is retrieval on Lychee, where SigLIP2 scores higher.}
    \label{fig:graphical_abstract}
\end{figure}

The core architecture of FOLIA integrates a vision encoder that retains the spatial feature grid, an expert dense grounding (EDG) mechanism, and an image--text alignment optimized for downstream tasks (Figure~\ref{fig:graphical_abstract}a--c).

Given an input leaf image $I \in \mathbb{R}^{H_0 \times W_0 \times C}$, where $H_0$ and $W_0$ denote the image height and width, and $C$ the number of color channels, FOLIA employs a Vision Transformer backbone $f_{img}$ (ViT-L/16, about 300M parameters, initialized from DINOv3) for visual feature extraction. Images are resized to $384 \times 384$ pixels, and the encoder produces a dense spatial feature grid $V = f_{img}(I) \in \mathbb{R}^{H \times W \times D}$, where $D$ is the embedding dimension and $H$, $W$ are the downsampled spatial dimensions of $H_0$ and $W_0$ after patch embedding. Rather than compressing this grid into a single global token, FOLIA retains the full grid, so that the geometric and textural features of symptoms at different scales, from micro-level necrotic spots to macro-level chlorosis, remain available for dense grounding (Section~\ref{sec:edg}). In parallel, a text encoder $f_{text}$ (BioGPT-Large) processes the paired diagnostic caption $c$ into a text embedding $t = f_{text}(c) \in \mathbb{R}^{D}$. BioGPT-Large is an autoregressive decoder without a \texttt{[CLS]} token, so $t$ is the final-layer hidden state of the last non-padding token of the caption, passed through a linear projection into the shared $D$-dimensional space and $L_2$-normalized. The text encoder is kept frozen throughout pretraining; only its projection head is trained. The text encoder processes up to 2048 BioGPT tokens (Table~\ref{tab:phases}). LeafMD captions name the crop, the disease or health state, and the primary symptoms in their opening sentences, and the symptom queries of Phase II are extracted from the full caption (Section~\ref{sec:edg}).

To bridge the modality gap and enable localized symptom grounding during pretraining, we introduce the EDG module, denoted as $\mathcal{E}$, which pairs an adaptive spatial pooling mechanism with an MoE router and a bank of expert networks $\{\mathcal{E}_1, \dots, \mathcal{E}_E\}$. Instead of compressing the visual sequence into a single global token (e.g., via a standard \texttt{[CLS]} token), this intermediate layer operates patch-by-patch. The router dynamically evaluates each spatial token within $V$ and assigns it to specialized expert networks based on local morphological features. By selectively activating these expert pathways, FOLIA produces a densely grounded visual representation $\hat{V} = \mathcal{E}(V, t)$ that preserves the input leaf's spatial topology.

The EDG module is a pretraining component: it shapes the image encoder during Phase II (Section~\ref{sec:curriculum}) but is not part of the inference pipeline of any downstream task. The two image-only tasks, few-shot classification and detection, use the image encoder $f_{img}$ alone: the linear probe is trained on its \texttt{[CLS]} embedding, and the detector uses its feature grid $V$ as the backbone; neither the EDG module nor the text encoder is involved. Because $f_{img}$ is initialized from DINOv3 and then pretrained on LeafMD, FOLIA and DINOv3 share the same architecture and initialization on these tasks and differ only in the LeafMD pretraining, so their difference isolates the contribution of the dataset and the pretraining objectives to the visual representation (Sections~\ref{sec:fewshot} and~\ref{sec:detection}). The two text-conditioned tasks, retrieval and VQA, use the global image embedding $v$, i.e., the vision encoder's \texttt{[CLS]} token projected into the shared space, together with the text embedding $t$ (Section~\ref{sec:ssl}). Because the \texttt{[CLS]} token is computed by the encoder before the EDG module, $v$ does not depend on any candidate caption or answer option; the text-conditioned representation $\hat{V}$ is used only by $\mathcal{L}_{\text{EDG}}$ during pretraining.

\subsection{Pretraining Objectives and Curriculum}
\label{sec:pretraining}

To systematically align the rich visual feature space with the complex epidemiological semantics of the agricultural domain, we pretrained FOLIA with two complementary objectives: a soft-target sigmoid loss ($\mathcal{L}_{\text{SSL}}$) for global image--text alignment (Section~\ref{sec:ssl}) and an expert dense grounding loss ($\mathcal{L}_{\text{EDG}}$) for localized symptom grounding (Section~\ref{sec:edg}). The two losses are combined in a two-phase training curriculum, in which Phase I uses only $\mathcal{L}_{\text{SSL}}$ and Phase II adds $\mathcal{L}_{\text{EDG}}$ (Section~\ref{sec:curriculum}; Figure~\ref{fig:graphical_abstract}b). Both phases use only image--text pairs.

\subsubsection{Soft-Target Sigmoid Loss for Contrastive Learning}
\label{sec:ssl}

During Phase I, the primary objective is to map the visual representation of leaf morphology into a shared semantic space with its corresponding textual diagnostic caption. Traditional vision-language contrastive learning frameworks (e.g., standard InfoNCE~\cite{infonce} loss) often treat all negative pairs equally, which is suboptimal in the agricultural domain where distinct diseases may share overlapping early-stage visual symptoms (e.g., generic chlorosis). 

To address this, we optimize FOLIA using a soft-target sigmoid loss, inspired by SigLIP~\cite{Zhai} and SCOLD~\cite{scold}. Unlike the standard softmax-based contrastive loss, which computes probabilities over the entire batch and normalizes across all negatives, the soft-target sigmoid loss treats each image--text pair independently as a binary classification problem. Two properties of this formulation matter here. First, because every pair is scored on its own, the loss does not depend on the large batches that softmax-based contrastive learning needs to supply enough negatives, which allows training with the batch sizes of Table~\ref{tab:phases}. Second, the per-pair formulation admits graded targets, so semantically related negatives (``hard negatives'') can be penalized less severely than unrelated ones (Eq.~\ref{eq:soft_target}).

Given a batch of $N$ image--text pairs, let $v_i \in \mathbb{R}^D$ represent the projected \texttt{[CLS]} embedding of the $i$-th image, and $t_j \in \mathbb{R}^D$ represent the embedding for the $j$-th text caption. The similarity score between any image $i$ and text $j$ is computed as the scaled dot product $s_{i,j} = \alpha\,(v_i \cdot t_j) + b$, where $v_i$ and $t_j$ are $L_2$-normalized, and $\alpha$ (a learnable scale, i.e., an inverse temperature) and $b$ (a learnable bias) are initialized following SigLIP~\cite{Zhai}. The soft-target sigmoid loss $\mathcal{L}_{\text{SSL}}$ for the batch is defined as
\begin{equation}
    \mathcal{L}_{\text{SSL}} = -\frac{1}{N} \sum_{i=1}^{N} \sum_{j=1}^{N} \left[ y_{i,j} \log\left(\sigma(s_{i,j})\right) + (1 - y_{i,j}) \log\left(1 - \sigma(s_{i,j})\right) \right]
\end{equation}
where $\sigma(\cdot)$ denotes the sigmoid function and $y_{i,j} \in [0,1]$ is the target for the pair. Strict instance discrimination would set $y_{i,j} = 1$ only for $i = j$ and $0$ otherwise, treating every other caption in the batch, including captions of the same crop--disease class, as a wrong answer. We instead derive the targets from the crop and disease labels attached to the captions (Eq.~\ref{eq:soft_target}): a pair receives the target 1 when the two samples belong to the same crop--disease class (which includes the paired caption itself), the target 0.5 when they share the crop but not the disease or health state, and 0 when the crops differ:
\begin{equation}
    y_{i,j} = \begin{cases} 1, & \text{same crop and disease class},\\ 0.5, & \text{same crop, different disease},\\ 0, & \text{otherwise}. \end{cases}
\label{eq:soft_target}
\end{equation}
The targets depend only on the labels, not on the embeddings, so no gradient flows through them. The intermediate target for same-crop pairs avoids penalizing the leaf morphology that all diseases of a host crop share (venation, lamina shape, surface texture), while keeping a margin of 0.5 between an exact disease match and a different disease of the same crop; pairs from different crops remain plain negatives.

\subsubsection{Expert Dense Grounding Loss}
\label{sec:edg}

While the global contrastive loss achieves coarse multimodal alignment in Phase I, agricultural diagnostics inherently require fine-grained spatial reasoning. To facilitate dense symptom routing, we introduce the EDG module $\mathcal{E}$ with its MoE router in Phase II, while retaining the Phase I alignment objective to mitigate catastrophic forgetting (Section~\ref{sec:curriculum}). Let the dense visual feature grid of the $i$-th image extracted by the image encoder be denoted as $V_i \in \mathbb{R}^{H \times W \times D}$, and the embedding of the comprehensive textual diagnostic caption be denoted as $t_i \in \mathbb{R}^{D}$. Unlike static pooling mechanisms, the MoE router operates on a patch-by-patch basis. It dynamically assigns each spatial token $p_k \in V_i$ (where $k = 1, \dots, H \times W$) to a specialized expert network based on both its visual morphology and rich textual context $t_i$. The router computes gating weights $G(p_k, t_i) \in \mathbb{R}^E$ over $E = 8$ experts and activates only the two experts with the largest gating logits for each token (top-2 routing):
\begin{equation}
    G(p_k, t_i) = \texttt{softmax}\big(\texttt{top}_2(W_g [p_k \parallel t_i])\big),
\end{equation}
where $W_g \in \mathbb{R}^{E \times 2D}$ is a learnable weight matrix, $[\cdot \parallel \cdot]$ denotes concatenation, and $\texttt{top}_2$ keeps the two largest logits and sets the others to $-\infty$, so that the softmax assigns zero weight to the remaining experts.

The output of the MoE layer for the $k$-th spatial token is the weighted sum of the outputs of the two selected experts:
\begin{equation}
    \hat{p}_k = \sum_{e=1}^{E} G(p_k, t_i)_e \cdot \mathcal{E}_e(p_k)
\end{equation}
\noindent where $\mathcal{E}_e(\cdot)$ represents the $e$-th expert network (implemented as an FFN). This formulation ensures that the visual representation $\hat{V} = \{\hat{p}_1, \dots, \hat{p}_{H \times W}\}$ is dense, spatially preserved, and explicitly conditioned on the diagnostic text.

To optimize this routing mechanism, we apply a localized contrastive loss between the
text embedding and the densely grounded spatial tokens $\hat{V}$. For each image $i$, the
corresponding caption $t_i$ is decomposed into a set of localized textual symptom queries
$q_{i,m}$, where $m = 1, \dots, M_i$. Queries are extracted via sentence-level splitting when
the caption describes multiple distinct symptoms across separate sentences, and via
keyphrase extraction (e.g., dependency parsing over symptom-descriptive noun phrases such as
``necrotic lesion'' or ``chlorotic margin'') when a single sentence contains multiple
localizable symptom mentions. Queries are extracted from the full caption; each query is a short phrase of 5–18 tokens. This yields $M_i$ symptom-level queries per image, in contrast to the single
global caption embedding $t_i$ used in Phase I.

We formulate the Expert Dense Grounding Loss ($\mathcal{L}_{\text{EDG}}$) to maximize the
mutual information between the aggregated region-level features and their corresponding
textual descriptions, averaged over the batch of $N$ images and each image's $M_i$ queries.

\begin{equation}
    \mathcal{L}_{\text{EDG}} = -\frac{1}{N}\sum_{i=1}^{N}\frac{1}{M_i}\sum_{m=1}^{M_i}
    \log \frac{\sum_{k \in \mathcal{P}_{i,m}} \exp(\hat{p}_{i,k} \cdot q_{i,m} / \tau)}
    {\sum_{j=1}^{H \times W} \exp(\hat{p}_{i,j} \cdot q_{i,m} / \tau)}
\end{equation}

where $\hat{p}_{i,k}$ and $\hat{p}_{i,j}$ denote the $k$-th and $j$-th spatially grounded
visual tokens of image $i$'s own $H \times W$ feature grid, $\mathcal{P}_{i,m}$ denotes the
set of positive spatial indices within image $i$'s grid that correspond to the visual region
described by query $q_{i,m}$, and $\tau$ is a temperature parameter. Positives and negatives for a given query are drawn
only from that image's own spatial grid, and $\mathcal{L}_{\text{EDG}}$ is averaged over all
$N$ images in the batch and their respective $M_i$ queries.

Because explicit pixel-level annotations for fine-grained symptoms are rarely available in real-world agricultural datasets, we dynamically discover the positive spatial set $\mathcal{P}_{i,m}$ during training via online pseudo-labeling. Specifically, for each textual query $q_{i,m}$, we compute a spatial similarity map $S_{i,m} \in \mathbb{R}^{H \times W}$ across all grounded visual tokens $\hat{p}_{i,j}$ of image $i$ under a stop-gradient operation, preventing the model from trivially optimizing $\hat{p}_{i,j}$ to inflate its own similarity score rather than learning meaningful localized grounding:
\begin{equation}
    S_{i,m,j} = \frac{\hat{p}_{i,j} \cdot q_{i,m}}{\|\hat{p}_{i,j}\| \|q_{i,m}\|}.
\end{equation}
The positive set $\mathcal{P}_{i,m}$ is then defined by selecting the indices of the $K_{\text{patch}}$ tokens with the highest similarity scores:
\begin{equation}
    \mathcal{P}_{i,m} = \operatorname*{arg\,top}_{K_{\text{patch}}} (S_{i,m}),
\end{equation}
with $K_{\text{patch}} = 16$, i.e., 2.78\% of the $24 \times 24 = 576$ visual tokens of a $384 \times 384$ image (Table~\ref{tab:phases}); $K_{\text{patch}}$ is distinct from the top-2 expert routing of the EDG module.
By iterating this self-labeling, the architecture leverages the coarse semantic overlap established during the global contrastive alignment (Phase I) to progressively refine and self-supervise its dense symptom grounding in Phase II.

\subsubsection{Two-Phase Training Curriculum}
\label{sec:curriculum}

FOLIA is pretrained in two sequential phases that use the same LeafMD image--text pairs but different combinations of the two losses defined above (Table~\ref{tab:phases}). This staged approach is designed to mitigate the risk of catastrophic forgetting while progressively shifting the model's inductive bias from coarse global alignment to fine-grained, localized symptom grounding.

\noindent\textbf{Phase I: Cross-Modal Alignment.} Phase I establishes a robust baseline for multimodal representation. The vision encoder and the two projection heads are trained with the soft-target sigmoid loss only while the text encoder remains frozen. This step aligns the \texttt{[CLS]} representation of leaf morphology with the overall diagnostic narrative of each caption; the MoE router is not yet used. The Phase I objective is
\begin{equation}
    \mathcal{L}_{\text{I}} = \mathcal{L}_{\text{SSL}}.
    \label{eq:phase1}
\end{equation}

\noindent\textbf{Phase II: Expert Dense Grounding.} Starting from the Phase I weights, Phase II introduces the MoE router and shifts the optimization toward dense grounding, explicitly training the model to map highly localized morphological anomalies, such as individual necrotic patches or subtle chlorotic margins, to their corresponding textual descriptors. To ensure that the globally aligned representation learned in Phase I is preserved rather than overwritten, the soft-target sigmoid loss is retained alongside the dense grounding loss:
\begin{equation}
    \mathcal{L}_{\text{II}} = \lambda_{\text{SSL}}\,\mathcal{L}_{\text{SSL}} + \lambda_{\text{EDG}}\,\mathcal{L}_{\text{EDG}},
    \label{eq:phase2}
\end{equation}
where $\lambda_{\text{SSL}}$ and $\lambda_{\text{EDG}}$ weight the two terms and are both set to 1.0 (Table~\ref{tab:phases}). No auxiliary load-balancing term is added for the experts: the gating is conditioned on the text embedding as well as on the visual token, which is expected to spread assignments across symptom types, although we did not analyze the routing statistics (Section~\ref{sec:discussion}).

\subsection{Multimodal Data for Pretraining}
\label{sec:leafmd}
\begin{figure}[!htbp]
    \centering
    \includegraphics[width=1\linewidth]{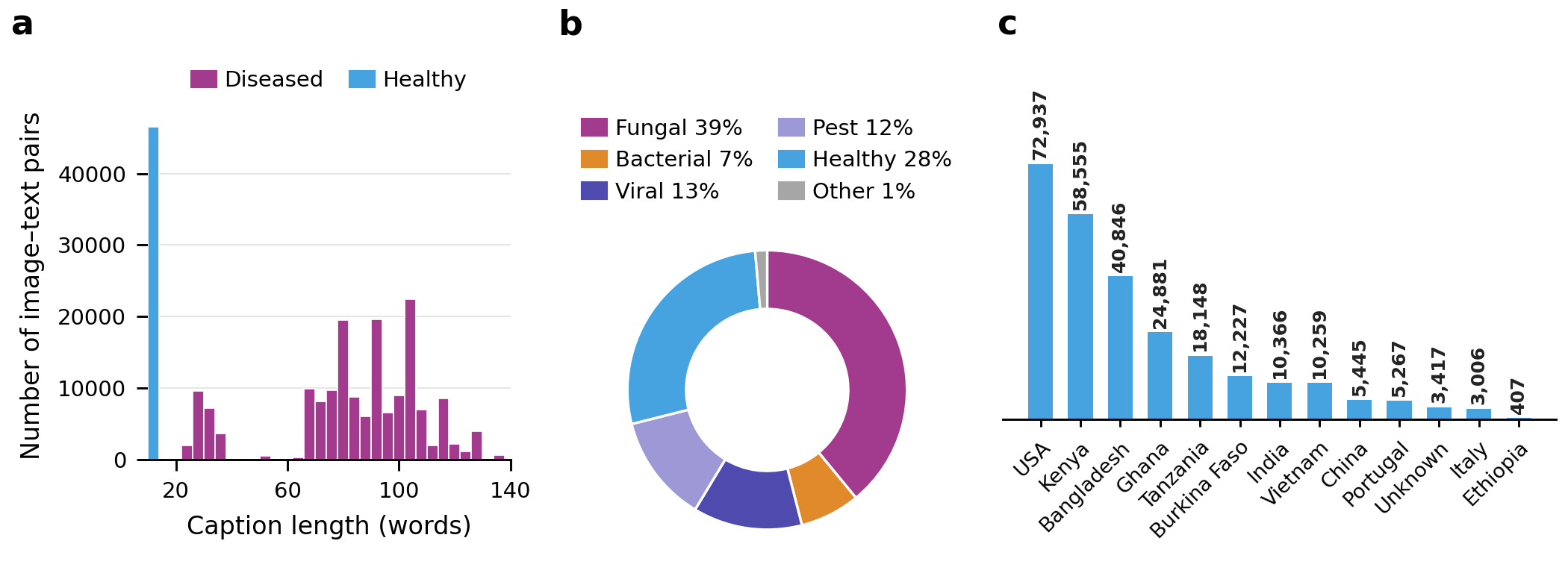}
    \caption{\textbf{Overview of the LeafMD dataset~\cite{Nguyen2026}.} LeafMD is a large-scale, multiregional multimodal plant disease dataset comprising 268,759 image--text pairs spanning 39 crop species, 195 crop--disease classes, and 12 geographic regions across tropical, subtropical, and temperate agricultural systems. \textbf{a}, Distribution of caption length (in words) for diseased-leaf captions and healthy-leaf captions, binned in intervals of four words. \textbf{b}, Composition of the dataset by biotic stressor category (fungal, bacterial, viral, pest, and other) and healthy samples, expressed as the percentage of images; other comprises algal, abiotic, and mixed-cause conditions. \textbf{c}, Number of raw images contributed by each country of origin, ordered from largest to smallest; the numbers above the bars give the exact counts, and Unknown denotes sources without a reported country.}
    \label{fig:leafmd}
\end{figure}

We pretrained FOLIA on LeafMD~\cite{Nguyen2026} (Figure~\ref{fig:leafmd}), a large-scale multimodal plant disease dataset of 268,759 aligned image--text pairs that extends our earlier LeafNet dataset~\cite{leafnet}. LeafMD is the only pretraining corpus for both the contrastive alignment phase and the dense grounding phase, which keeps the domain consistent throughout optimization. LeafMD encompasses a highly diverse distribution of plant leaf disease image data, covering 195 disease and healthy classes across 39 distinct crop species and 12 geographic regions spanning tropical, subtropical, and temperate agricultural systems. It comprises a wide range of major staple crops, fruit trees, and cash crops, and captures diverse biotic stressors, including fungal, bacterial, and viral infections, as well as pest damage. 

Crucially for our methodology, each image in LeafMD is paired with a literature-grounded diagnostic caption rather than a simple class label; two captions are reproduced verbatim in \ref{app:captions}. These captions were constructed through an expert-guided pipeline~\cite{Nguyen2026}, in which annotators first wrote concise reference descriptions based on peer-reviewed plant pathology literature, which were then used to guide large language model-based generation of image-specific captions, followed by multi-model quality scoring and expert revision. Manual validation confirmed consistency between crop and disease labels and their ground-truth annotations across all evaluated samples, indicating high annotation reliability. Notably, LeafMD provides caption-level supervision only, without explicit pixel- or region-level symptom annotations, which motivates the pseudo-labeling strategy introduced in Section~\ref{sec:edg}.

These captions detail the temporal progression of the pathology, describing early-stage indicators (e.g., localized chlorosis) and late-stage manifestations (e.g., widespread necrosis). During Phase I, these dense captions are leveraged for global contrastive alignment. In Phase II, the MoE routing mechanism uses the same rich textual supervision to effectively learn fine-grained, localized symptom grounding.

\subsection{Pretraining Setup}
FOLIA was pretrained with PyTorch distributed data parallelism on four NVIDIA GeForce RTX 4090 GPUs (24 GB each) in bf16 mixed precision, using AdamW~\cite{adamw} with FP32 optimizer states and parameter-group learning rates: $1 \times 10^{-4}$ for the projection heads and the EDG module and $1 \times 10^{-5}$ for the DINOv3-initialized vision backbone. The text encoder (BioGPT-Large, 1.5B parameters) is frozen, so the trainable parameters comprise the full ViT-L/16 vision backbone (about 300M), the EDG module, and the two projection heads (Table~\ref{tab:phases}); the total model size is about 2B parameters. Activation checkpointing is enabled in the transformer blocks of the vision encoder, and the global batch sizes of Table~\ref{tab:phases} are realized with a per-GPU micro-batch of 4 and gradient accumulation (4 steps in Phase I and 2 in Phase II). Images are resized to $384 \times 384$ pixels, giving a $24 \times 24$ grid of 576 visual tokens. The remaining hyperparameters of the two training phases are provided in Table~\ref{tab:phases}.

\begin{table}[!htbp]
\centering
\footnotesize
\caption{Hyperparameter configurations for the two-phase pretraining curriculum of FOLIA. Settings that are identical in both phases are repeated in both columns. Trainable parameters comprise the vision backbone, the EDG module, and the two projection heads; the text encoder is frozen. In Phase I, the EDG module is not used, so its settings are marked ``--''.}
\label{tab:phases}
\setlength{\tabcolsep}{6pt}
\begin{tabular}{@{}l c c@{}}
\toprule
\textbf{Configuration} & \textbf{Phase I} & \textbf{Phase II} \\
\midrule
\multicolumn{3}{@{}l}{\textit{Model}} \\
Vision Backbone & ViT-L/16~\cite{vit} (300M) & ViT-L/16~\cite{vit} (300M) \\
Vision Initialization & DINOv3 & Phase I weights \\
Text Encoder & BioGPT-Large~\cite{biogpt} (1.5B) & BioGPT-Large~\cite{biogpt} (1.5B) \\
Text Encoder Weights & frozen & frozen \\
Input Resolution & $384 \times 384$ & $384 \times 384$ \\
Max Caption Length (tokens) & 2048 & 2048 \\
Trainable Parameters & $\sim$0.3B & $\sim$0.3B \\
Total Parameters & $\sim$2B & $\sim$2B \\
Experts $E$ (EDG) & -- & 8 \\
Expert Routing & -- & top-2 \\
$K_{\text{patch}}$ (positives per query) & -- & 16 \\
\midrule
\multicolumn{3}{@{}l}{\textit{Objective}} \\
$\lambda_{\text{SSL}}$ & 1.0 & 1.0 \\
$\lambda_{\text{EDG}}$ & 0.0 & 1.0 \\
\midrule
\multicolumn{3}{@{}l}{\textit{Optimization}} \\
Batch Size (global) & 64 & 32 \\
Micro-batch per GPU & 4 & 4 \\
Gradient Accumulation Steps & 4 & 2 \\
Mixed Precision & bf16 & bf16 \\
Activation Checkpointing & Yes & Yes \\
Optimizer & AdamW~\cite{adamw} & AdamW~\cite{adamw} \\
Learning Rate (projection heads, EDG) & $1 \times 10^{-4}$ & $1 \times 10^{-4}$ \\
Learning Rate (vision backbone) & $1 \times 10^{-5}$ & $1 \times 10^{-5}$ \\
Weight Decay & 0.05 & 0.01 \\
LR Schedule & Cosine & Cosine \\
Warmup Ratio & 0.1 & 0.05 \\
Epochs & 50 & 20 \\
\bottomrule
\end{tabular}
\end{table}

\subsection{Experimental Setup}
\label{sec:implementation}
\noindent \textbf{Benchmark Datasets.} LeafMD was used only for pretraining, and FOLIA was pretrained on the entire LeafMD corpus. All downstream evaluations were performed on 12 independent, publicly available benchmark datasets (Table~\ref{tab:benchmark}) that are not part of LeafMD. None of the benchmark images is included in LeafMD; the benchmark datasets were collected and released independently of it. We evaluated on external benchmarks rather than held-out portions of LeafMD for two reasons. First, a foundation model is meant to transfer to data it has not seen during pretraining; benchmarks collected independently, by different groups, with different cameras, backgrounds, and labeling conventions, test this out-of-distribution generalization directly. Second, LeafMD provides caption-level supervision only (Section~\ref{sec:leafmd}), whereas the downstream tasks require task-specific annotations (class labels, bounding boxes, or question--answer pairs) that are available only in dedicated benchmarks.

The benchmarks cover eleven crops plus the multi-species AgMMU benchmark, with a broad range of disease manifestations and dataset sizes (Table~\ref{tab:benchmark}). To test generalization under real-world environmental noise and complex backgrounds, most of them, namely Grape~\cite{grape}, Lemon~\cite{lemon}, Lychee, Durian~\cite{durian}, Cotton~\cite{cotton}, Potato~\cite{potato}, and AgMMU~\cite{agmmu}, contain images captured in the field rather than under controlled conditions, and PriBeL~\cite{pribel} combines field images with images taken in a controlled environment. \ref{app:distribution} gives the collection details and class distribution of each dataset. Different tasks use different subsets of these benchmarks because each task requires a specific type of annotation, and no single public plant disease dataset provides all of them:
\begin{itemize}
    \item \textbf{Zero-shot multimodal retrieval} requires labeled images (crop and disease or, for Mandarin and BDMANGO, crop and cultivar) from which matching text descriptions can be formed. We used nine such datasets covering nine crops: Grape, Lychee, Mandarin, Durian, PriBeL, Cotton, BDMANGO, Potato, and AD. For each class, the text side of a retrieval pair is a descriptive caption in the style of the LeafMD captions, naming the crop and the disease and summarizing its symptoms (e.g., ``An image of an apple leaf infected with powdery mildew \ldots''; Figure~\ref{fig:graphical_abstract}c).
    \item \textbf{Few-shot classification} requires class labels and enough images per class to draw up to 32 training samples per class while keeping a separate test set. We used Lychee (3,768 images, 10 classes), Maize (799 images, 7 classes), and Lemon (1,354 images, 9 classes), which were selected to cover different crop types (a tropical fruit tree, a cereal, and a citrus crop), numbers of classes (7--10), and dataset sizes (799--3,768 images). Two of them, Maize and Lemon, are not used in the retrieval evaluation, which extends the range of crops covered by the benchmarks. Few-shot training samples were drawn from the training split of each dataset, and accuracy was measured on its held-out test split.
    \item \textbf{Leaf disease detection} requires bounding-box annotations. We used Durian, PriBeL, and Potato. PriBeL provides bounding-box annotations; Durian and Potato provide only image-level labels, so we annotated bounding boxes for these two datasets using Roboflow\footnote{\url{https://roboflow.com}}, keeping the disease classes of each dataset.
    \item \textbf{Visual question answering} requires expert-verified question--answer pairs. We used the 609 multiple-choice questions in four categories of AgMMU~\cite{agmmu}, a benchmark built from real questions that growers submitted to USDA Cooperative Extension experts and verified by human annotators (see Task Protocols below). AgMMU is independent of LeafMD and of the other benchmarks.
\end{itemize}

\begin{table}[!htbp]
    \centering
    \footnotesize
    \caption{Benchmark datasets used for downstream evaluation. None of these datasets is used for pretraining. ``In the wild'' marks datasets with images captured under field conditions, and ($\checkmark$) marks datasets that combine field images with laboratory or controlled-environment images; a check mark under a task indicates that the dataset is used to evaluate that task. Images is the number of original (non-augmented) images. $^\dagger$For AgMMU, the number of multiple-choice questions and of question categories evaluated. Collection details and per-class counts are given in \ref{app:distribution}. Lychee and Maize have no accompanying publication; they are available at \url{https://data.mendeley.com/datasets/jb7w4452pg/1} and \url{https://doi.org/10.17632/sb4wwjs8bz.1}, respectively.}
    \label{tab:benchmark}
    \setlength{\tabcolsep}{2.5pt}
    \begin{tabular}{@{}l l c c c c c c c@{}}
        \toprule
        \multirow{2}{*}{\textbf{Dataset}} & \multirow{2}{*}{\textbf{Crop}} & \multirow{2}{*}{\textbf{Images}} & \multirow{2}{*}{\textbf{Classes}} & \multirow{2}{*}{\textbf{\makecell{In the\\wild}}} & \multicolumn{4}{c}{\textbf{Downstream Tasks}} \\
        \cmidrule(l){6-9}
        & & & & & \textbf{\makecell{Multimodal\\Retrieval}} & \textbf{\makecell{Few-shot\\Classification}} & \textbf{VQA} & \textbf{Detection}\\
        \midrule
        Grape~\cite{grape}       & Grapevine & 5{,}267 & 5  & $\checkmark$ & $\checkmark$ &              &              &              \\
        Lemon~\cite{lemon}       & Lemon     & 1{,}354 & 9  & $\checkmark$ &              & $\checkmark$ &              &              \\
        Lychee                   & Lychee    & 3{,}768 & 10 & $\checkmark$ & $\checkmark$ & $\checkmark$ &              &              \\
        Maize                    & Maize     & 799 & 7  &  &            & $\checkmark$ &              &              \\
        Mandarin~\cite{madarin}  & Mandarin  & 1{,}917 & 4  &              & $\checkmark$ &              &              &              \\
        Durian~\cite{durian}     & Durian    & 2{,}595 & 6  & $\checkmark$ & $\checkmark$ &              &              & $\checkmark$ \\
        PriBeL~\cite{pribel}     & Betel     & 1{,}800 & 3  & ($\checkmark$) & $\checkmark$ &              &              & $\checkmark$ \\
        Cotton~\cite{cotton}     & Cotton    & 1{,}373 & 5  & $\checkmark$ & $\checkmark$ &              &              &              \\
        BDMANGO~\cite{bdmango}   & Mango     &   837   & 6  &              & $\checkmark$ &              &              &              \\
        Potato~\cite{potato}     & Potato    & 3{,}076 & 7  & $\checkmark$ & $\checkmark$ &              &              & $\checkmark$ \\
        AgMMU~\cite{agmmu}       & Multiple  & 609$^\dagger$ & 4$^\dagger$ & $\checkmark$ &              &              & $\checkmark$ &              \\
        AD~\cite{ad}             & Tomato    &   502   & 4  &              & $\checkmark$ &              &              &              \\
        \bottomrule
    \end{tabular}
\end{table}

\noindent \textbf{Input Resolution.} All images are resized to $384 \times 384$ pixels, both during pretraining and in every downstream evaluation (Table~\ref{tab:phases}).

\noindent \textbf{Evaluation Metrics.} We used one standard primary metric for each task and, for retrieval and few-shot classification, additional secondary metrics; all metrics are reported as percentages (\%).
\begin{itemize}
    \item \textbf{Recall@$K$} (multimodal retrieval). Recall@$K$ is the percentage of queries for which a correct match appears among the top $K$ candidates retrieved from the other modality; Recall@1 therefore counts a query as correct only when the single highest-ranked candidate is a correct match. Because multiple images in agricultural datasets can share the same crop--disease combination, we used a multi-positive definition in which any candidate with the same crop and class label as the query is counted as a correct match. We computed Recall@$K$ in both directions, image-to-text and text-to-image, and report their mean. Recall@1 is the primary metric; Recall@2 and Recall@3 are reported as secondary metrics.
    \item \textbf{Accuracy} (few-shot classification and VQA). The percentage of test images assigned to the correct class, or of multiple-choice questions answered correctly.
    \item \textbf{Macro F1 and macro AUROC} (few-shot classification, secondary). Macro F1 is the unweighted mean over classes of the per-class F1 score, the harmonic mean of precision and recall; because every class has the same weight regardless of its size, it is not dominated by the majority classes of imbalanced datasets such as Lychee (\ref{app:distribution}). Macro AUROC is the unweighted mean over classes of the area under the receiver operating characteristic curve, computed one-vs-rest from the classifier's class scores; it does not depend on a decision threshold and measures how well the classifier ranks the images of each class above those of the other classes.
    \item \textbf{mAP@0.5} (detection). The mean, over object classes, of the average precision computed at an intersection-over-union threshold of 0.5 between predicted and ground-truth boxes.
\end{itemize}

\noindent \textbf{Comparison Setup.} We compared FOLIA against a diverse set of state-of-the-art vision-language and vision-only baselines (Table~\ref{tab:model_comparison}): multimodal large language models (MLLMs; QwenVL3~\cite{qwen3}, InternVL 3.5~\cite{internvl3}, and Gemma 4~\cite{deepmindXXXXgemma}), CLIP-based contrastive models (SigLIP2~\cite{siglig2}, EVA-CLIP~\cite{evalip}, and OpenAI-CLIP\footnote{\url{https://huggingface.co/openai/clip-vit-large-patch14}}), domain-specific foundation models (BioCLIP2~\cite{bioclip2}, SCOLD~\cite{scold}, and AgriCLIP~\cite{agriclip}), and a general vision-only model (DINOv3~\cite{dinov3}). Because these models have different capabilities, each task was evaluated with the baselines that can perform it. Retrieval requires a shared image--text embedding space, so it was evaluated with the contrastive and domain-specific models; MLLMs generate text rather than embeddings, and DINOv3 has no text encoder. VQA was evaluated with all vision-language models, and we additionally report the results of LLaVA-OneVision and three proprietary models from the original AgMMU evaluation~\cite{agmmu}. Few-shot classification and detection use only the image encoder, so for these tasks we compared FOLIA with the two strongest domain-specific encoders (SCOLD and BioCLIP2) and the two strongest general-purpose encoders (DINOv3 and SigLIP2). Including DINOv3 also allows a direct comparison between vision-only and vision-language pretraining.

\noindent \textbf{Task Protocols.} None of the four tasks fine-tunes FOLIA's encoders; the protocols are as follows.

\noindent \textit{Zero-shot multimodal retrieval.} The images of each dataset and its class captions (Benchmark Datasets above) are encoded by the image and text encoders of each model, and candidates are ranked by cosine similarity in the shared embedding space, in both the image-to-text and the text-to-image direction. For FOLIA, the image side is the global image embedding $v$ and the text side the caption embedding $t$ (Section~\ref{sec:architecture}).

\noindent \textit{Few-shot classification.} Few-shot transfer was evaluated by linear probing, which directly tests the quality of the pretrained visual features. For each dataset (Lychee, Maize, and Lemon) and each shot setting $k \in \{8, 16, 32\}$, we randomly sampled $k$ labeled training images per class, extracted image embeddings with the frozen image encoder of each model (for FOLIA, the image encoder alone, without the EDG module or the text encoder; Section~\ref{sec:architecture}), trained a linear classifier on these embeddings, and evaluated it on the held-out test images of the same dataset. Unlike CLIP-style zero-shot classification, this setting uses no text prompts (e.g., ``a photo of a leaf with \_\_\_''), and the text encoder is not used, so models with and without a text encoder (such as the vision-only DINOv3) are compared on equal terms. Each setting was repeated ten times with different randomly sampled training sets.

\noindent \textit{Visual question answering.} AgMMU~\cite{agmmu} is a knowledge-intensive agricultural benchmark distilled from 116,231 real conversations in which growers submitted photos and questions to USDA-authorized Cooperative Extension experts; its multiple-choice questions (MCQs), each paired with one or more real-world images and four answer options, were extracted automatically and then verified by human annotators. We used the publicly released evaluation file (772 MCQs; the original paper reports 746) and evaluated the four categories that can be answered from the visual content of the image: Disease (140 MCQs), Insect/Pest (144), Species (146), and Symptom (179), for a total of 609 MCQs. The Management category (163 MCQs) was excluded because its questions ask for treatment or cultural-practice recommendations that are not grounded in the image, and FOLIA was not trained for management tasks. FOLIA and the other CLIP-based models do not generate text, so they answer each MCQ through image--text alignment alone: the four options are encoded by the text encoder and the image by the image encoder (for the 383 questions that come with two to ten images, the image embeddings are averaged), and the option with the highest similarity to the image embedding is selected. The generative MLLMs received all images of the question, the question text, and the four options labeled A--D, and were asked to output the letter of the selected option with greedy decoding; replies from which no option letter could be parsed were counted as incorrect (15 replies for Gemma~4, none for the other models). One Species question (faq-id 596770) has no answer key in the released file; it is kept in the denominator and counted as incorrect for every model, so that the category sizes remain 140, 144, 146, and 179. Results for LLaVA-OneVision-8B and the proprietary models (GPT-4o-mini, Gemini~1.5~Pro, and Claude~3~Haiku) were taken from the original AgMMU evaluation~\cite{agmmu} and re-averaged over the same four categories. Accuracy is the percentage of correctly answered MCQs, and the average is the unweighted mean over the four categories.

\noindent \textit{Leaf disease detection.} The detection task is to localize disease symptoms on each leaf with bounding boxes and to assign each box its disease class, on Durian, PriBeL, and Potato. Detection is a vision-only task in our setting: the detector receives only the RGB image, and neither FOLIA's text encoder nor its EDG module is used (Section~\ref{sec:architecture}), so this experiment isolates the quality of the visual representation learned during vision-language pretraining. We used YOLOv8~\cite{yolov8} as the detection framework and replaced its default visual encoder with backbones initialized from FOLIA, the vision-only DINOv3, and the vision-language models SCOLD, BioCLIP2, and SigLIP2. The detector neck and head, training schedule, input resolution, and optimization settings were kept identical for all backbones, so that performance differences reflect the quality of the underlying visual representations rather than changes in the detector design. Performance was measured by mAP@0.5.

\noindent \textbf{Statistical Analysis.} For retrieval, the uncertainty of the average Recall@1 was estimated by non-parametric bootstrapping with 1,000 resamples and is reported as the 95\% confidence interval (CI) of the bootstrap distribution; differences between FOLIA and each baseline were assessed with a two-sided bootstrap $t$-test. For few-shot classification, each setting was repeated with ten random draws of the training samples; the resulting accuracy distributions are summarized with box plots, and all three metrics are additionally reported as means over the three datasets and three shot settings. For VQA, the 95\% CI of each average accuracy was computed from the binomial standard errors of the four category accuracies, using the number of questions per category, and differences between two models were tested with a two-sided $z$-test on the difference of their average accuracies.

\begin{table*}[!htbp]
\centering
\footnotesize
\caption{Baseline models compared with FOLIA. Params is the total number of parameters; for Gemma 4, E4B denotes the effective-4B model, which has about 8B parameters in total. A check mark indicates that the model was evaluated on that task in this study; tasks are left blank when a model cannot perform them (e.g., retrieval for generative MLLMs or for the vision-only DINOv3) or was not among the strongest baselines selected for that task (Section~\ref{sec:implementation}).}
\label{tab:model_comparison}
\setlength{\tabcolsep}{2pt}
\begin{tabular}{@{}lccccccc@{}}
\toprule
\multirow{2}{*}{\textbf{Model}} & \multirow{2}{*}{\textbf{Params}} & \multirow{2}{*}{\textbf{\makecell{Training\\Dataset}}} & \multirow{2}{*}{\textbf{Domain}} & \multicolumn{4}{c}{\textbf{Evaluated in this study}} \\ 
\cmidrule(l){5-8} 
 &  &  &  & \textbf{Retrieval} & \textbf{\makecell{Few-shot\\Classif.}} & \textbf{VQA} & \textbf{Detection} \\ 
\midrule
\multicolumn{8}{@{}l}{\textit{Multimodal large language models (MLLMs)}} \\
QwenVL3~\cite{qwen3}          & 8B   & Web/Multimodal   & General          &            &            & \checkmark &            \\
InternVL 3.5~\cite{internvl3} & 1B & Multilingual VL  & General          &            &            & \checkmark &            \\
Gemma 4~\cite{deepmindXXXXgemma}         & E4B  & Web/Multimodal   & General          &            &            & \checkmark &            \\ 
\midrule
\multicolumn{8}{@{}l}{\textit{CLIP-based contrastive models}} \\
SigLIP2~\cite{siglig2}        & 400M & WebLI            & General          & \checkmark & \checkmark & \checkmark & \checkmark \\
EVA-CLIP~\cite{evalip}        & 1B   & LAION-400M       & General          & \checkmark &            & \checkmark &            \\
OpenAI-CLIP                   & 428M & WIT-400M         & General          & \checkmark &            & \checkmark &            \\ 
\midrule
\multicolumn{8}{@{}l}{\textit{Domain-specific foundation models}} \\
BioCLIP2~\cite{bioclip2}      & 428M & TreeOfLife-200M  & Biology          & \checkmark & \checkmark & \checkmark & \checkmark \\
SCOLD~\cite{scold}            & 171M & LeafNet          & Plant Pathology  & \checkmark & \checkmark & \checkmark & \checkmark \\
AgriCLIP~\cite{agriclip}      & --   & ALive            & Agriculture      & \checkmark &            & \checkmark &            \\ 
\midrule
\multicolumn{8}{@{}l}{\textit{General vision-only models}} \\
DINOv3~\cite{dinov3}          & 300M & LVD-1689M        & General          &            & \checkmark &            & \checkmark \\
\midrule
\multicolumn{8}{@{}l}{\textit{Proposed}} \\
\textbf{FOLIA (Ours)}         & 2B   & LeafMD           & Plant Pathology & \checkmark & \checkmark & \checkmark & \checkmark \\ 
\bottomrule
\end{tabular}
\end{table*}

\section{Results}
\subsection{Zero-Shot Cross-Modal Retrieval}
\label{sec:retrieval}
\begin{figure}[H]
    \centering
    \includegraphics[width=\linewidth]{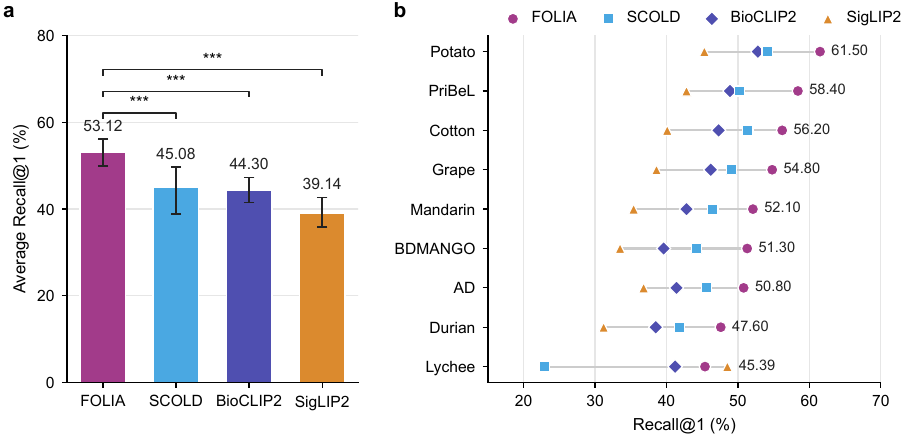}
    \caption{\textbf{Zero-shot multimodal retrieval performance of FOLIA and the three strongest baselines across agricultural benchmarks.} \textbf{a,} Average Recall@1 (\%) performance comparison of the proposed FOLIA framework against the top three baseline vision-language models (SCOLD, BioCLIP2, and SigLIP2). Bar heights represent the mean Recall@1 score aggregated across all nine out-of-distribution downstream datasets. Error bars denote the 95\% confidence interval derived from $n = 1{,}000$ bootstrap resamples (Table~\ref{tab:retrieval_recallk}). Statistical significance between FOLIA and the baseline models was determined using a bootstrapping two-sided $t$-test ($^{***}$ $P < 0.001$). \textbf{b,} Dataset-specific Recall@1 (\%) of the same four models on the nine retrieval benchmarks, ordered by FOLIA's score. Grey lines span the range of the four models on each dataset, and the numbers give FOLIA's Recall@1.}
    \label{fig:retrieval}
\end{figure}

A key feature of a multimodal foundation model is its ability to perform downstream tasks without further training, such as zero-shot cross-modal retrieval~\cite{scold}. We therefore evaluated FOLIA and six contrastive baselines on nine agricultural benchmark datasets spanning diverse crops and disease-related visual--text distributions, using Recall@1 as the primary metric (Section~\ref{sec:implementation}). FOLIA achieved the best overall retrieval performance, with an average Recall@1 of 53.12\% across the nine datasets (Figure~\ref{fig:retrieval}a and Table~\ref{tab:retrieval_performance}). The domain-specific models SCOLD (45.08\%) and BioCLIP2 (44.30\%) ranked second and third, followed by the general-purpose contrastive models SigLIP2 (39.14\%), EVA-CLIP (32.88\%), and OpenAI-CLIP (29.42\%). The agriculture-specific AgriCLIP had the lowest average Recall@1 (25.24\%), showing that agricultural pretraining alone does not guarantee strong retrieval of fine-grained disease symptoms. FOLIA improved on the average Recall@1 of the strongest baseline, SCOLD, by 8.04 percentage points and on that of the weakest, AgriCLIP, by 27.88 percentage points.

At the aggregate level, FOLIA significantly outperformed each of the three strongest baselines in the bootstrap analysis ($P < 0.001$; Figure~\ref{fig:retrieval}a), with margins of 8.04, 8.82, and 13.98 percentage points over SCOLD, BioCLIP2, and SigLIP2, respectively. The dataset-wise profile (Figure~\ref{fig:retrieval}b) shows that this advantage was not driven by a few datasets. FOLIA's Recall@1 ranged from 45.39\% on Lychee to 61.50\% on Potato, a spread of 16.11 percentage points, and was at least 47.60\% on every dataset except Lychee. SCOLD, the strongest baseline on average, was far less uniform: its Recall@1 ranged from 22.86\% on Lychee to 54.10\% on Potato, a spread of 31.24 percentage points. SigLIP2 had a spread similar to that of FOLIA (31.20\%--48.52\%), but at a consistently lower level. The relative difficulty of the datasets was also consistent across models: Potato yielded the highest Recall@1 for six of the seven models, and Durian yielded the lowest for five of the seven. Even on Durian, FOLIA reached 47.60\%, 5.80 percentage points above the best baseline.

\begin{table}[!htbp]
    \centering
    \footnotesize
    \caption{Zero-shot multimodal retrieval performance (Recall@1, \%) on nine agricultural benchmark datasets. Avg.\ is the unweighted mean over the nine datasets. The best performance is highlighted in \textbf{bold}, and the second-best in \textit{italic}.}
    \label{tab:retrieval_performance}
    \setlength{\tabcolsep}{1.5pt}
    \begin{tabular}{@{}l cccccccccc@{}}
        \toprule
        \multirow{2}{*}{\textbf{Model}} & \multicolumn{10}{c}{\textbf{Datasets}} \\
        \cmidrule(l){2-11}
        & \textbf{Grape} & \textbf{Lychee} & \textbf{Mandarin} & \textbf{Durian} & \textbf{PriBeL} & \textbf{Cotton} & \textbf{BDMANGO} & \textbf{Potato} & \textbf{AD} & \textbf{Avg.} \\
        \midrule
        OpenAI-CLIP & 29.80 & 32.15 & 27.60 & 21.40 & 34.50 & 31.80 & 23.50 & 38.60 & 25.40 & 29.42 \\
        EVA-CLIP~\cite{evalip} & 33.45 & 35.80 & 31.20 & 24.90 & 38.10 & 35.60 & 26.10 & 42.10 & 28.70 & 32.88 \\
        SigLIP2~\cite{siglig2} & 38.60 & \textbf{48.52} & 35.40 & 31.20 & 42.80 & 40.10 & 33.50 & 45.30 & 36.80 & 39.14 \\
        AgriCLIP~\cite{agriclip} & 25.14 & 28.40 & 22.35 & 18.70 & 31.05 & 26.40 & 19.80 & 34.20 & 21.10 & 25.24 \\
        BioCLIP2~\cite{bioclip2} & 46.20 & 41.21 & 42.80 & 38.50 & 48.90 & 47.30 & 39.60 & 52.80 & 41.40 & 44.30 \\
        SCOLD~\cite{scold} & \textit{49.10} & 22.86 & \textit{46.50} & \textit{41.80} & \textit{50.20} & \textit{51.40} & \textit{44.20} & \textit{54.10} & \textit{45.60} & \textit{45.08} \\
        FOLIA (Ours) & \textbf{54.80} & \textit{45.39} & \textbf{52.10} & \textbf{47.60} & \textbf{58.40} & \textbf{56.20} & \textbf{51.30} & \textbf{61.50} & \textbf{50.80} & \textbf{53.12} \\
        \bottomrule
    \end{tabular}
\end{table}

Across individual datasets, FOLIA achieved the highest Recall@1 on eight of the nine benchmarks: Grape, Mandarin, Durian, PriBeL, Cotton, BDMANGO, Potato, and AD (Table~\ref{tab:retrieval_performance}). On all eight, the second-best model is SCOLD, and FOLIA's margin over it ranged from 4.80 percentage points on Cotton to 8.20 percentage points on PriBeL, with the largest gains on PriBeL (+8.20), Potato (+7.40), and BDMANGO (+7.10). The gains on BDMANGO (+7.10) and Mandarin (+5.60) are notable because the classes of these two datasets are cultivars rather than diseases (\ref{app:distribution}), suggesting that FOLIA's representations also transfer to non-disease distinctions between plant leaves. Lychee was the only exception: SigLIP2 achieved the highest Recall@1 (48.52\%), and FOLIA ranked second (45.39\%), ahead of BioCLIP2 (41.21\%) and far ahead of SCOLD (22.86\%). FOLIA therefore did not inherit the weakness of its predecessor on this dataset, improving on SCOLD by 22.53 percentage points. Lychee also has the largest number of classes (10) among the retrieval benchmarks, which makes top-1 retrieval more demanding. Overall, these results show that FOLIA's zero-shot retrieval advantage is both large on average and consistent across heterogeneous agricultural domains.

The advantage of FOLIA was also robust to sampling uncertainty and not limited to top-1 retrieval (Table~\ref{tab:retrieval_recallk}). The bootstrap 95\% CI of FOLIA's average Recall@1 (49.97--56.18\%) did not overlap with that of any baseline, including the two strongest, SCOLD (38.85--49.78\%) and BioCLIP2 (41.52--47.33\%). FOLIA also achieved the highest Recall@2 (75.09\%) and Recall@3 (87.95\%), 6.84 percentage points above the best baseline at Recall@2 (SCOLD, 68.25\%) and 4.85 percentage points above the best baseline at Recall@3 (BioCLIP2, 83.10\%). As expected, the margins narrowed as $K$ increased, because every additional candidate gives each model another chance to retrieve a correct match. On PriBeL, which has only three classes and therefore three captions, image-to-text Recall@3 is 100\% for every model by construction, so the Recall@3 averages are informative mainly through the other eight datasets and the text-to-image direction. The ranking of the models was the same at all three cutoffs, except that BioCLIP2 overtook SCOLD at Recall@3 by 0.05 percentage points (83.10\% vs.\ 83.05\%).

\begin{table}[!htbp]
    \centering
    \footnotesize
    \caption{Aggregate zero-shot retrieval performance (\%), averaged over the nine retrieval datasets. Recall@1 is the Avg.\ column of Table~\ref{tab:retrieval_performance}, and 95\% CI is its bootstrap 95\% confidence interval (Section~\ref{sec:implementation}). Recall@2 and Recall@3 count a query as correct when a correct match is among the top two or three candidates. The best performance is highlighted in \textbf{bold}, and the second-best in \textit{italic}. $^*$PriBeL has only three classes and therefore three captions, so image-to-text Recall@3 on PriBeL is 100\% for every model by construction; the Recall@3 averages include PriBeL as computed.}
    \label{tab:retrieval_recallk}
    \begin{tabular}{@{}l c c c c@{}}
        \toprule
        \textbf{Model} & \textbf{Recall@1} & \textbf{95\% CI} & \textbf{Recall@2} & \textbf{Recall@3}$^*$ \\
        \midrule
        OpenAI-CLIP              & 29.42 & 26.10--32.86 & 53.10 & 71.25 \\
        EVA-CLIP~\cite{evalip}   & 32.88 & 29.48--36.45 & 56.85 & 74.50 \\
        SigLIP2~\cite{siglig2}   & 39.14 & 35.80--42.69 & 63.20 & 79.65 \\
        AgriCLIP~\cite{agriclip} & 25.24 & 22.16--28.60 & 48.35 & 66.80 \\
        BioCLIP2~\cite{bioclip2} & 44.30 & 41.52--47.33 & 67.95 & \textit{83.10} \\
        SCOLD~\cite{scold}       & \textit{45.08} & 38.85--49.78 & \textit{68.25} & 83.05 \\
        FOLIA (Ours)             & \textbf{53.12} & 49.97--56.18 & \textbf{75.09} & \textbf{87.95} \\
        \bottomrule
    \end{tabular}
\end{table}

\subsection{Few-Shot Classification}
\label{sec:fewshot}
Beyond zero-shot evaluation, an important feature of a domain-specialized foundation model is its ability to adapt effectively when only a few labeled examples are available. We assessed this few-shot transferability by linear probing on Lychee, Maize, and Lemon with 8, 16, and 32 labeled samples per class (Section~\ref{sec:implementation}), comparing FOLIA with the two strongest domain-specific encoders (SCOLD and BioCLIP2) and the two strongest general-purpose encoders (DINOv3 and SigLIP2).

\begin{figure}[!htbp]
    \centering
    \includegraphics[width=1\linewidth]{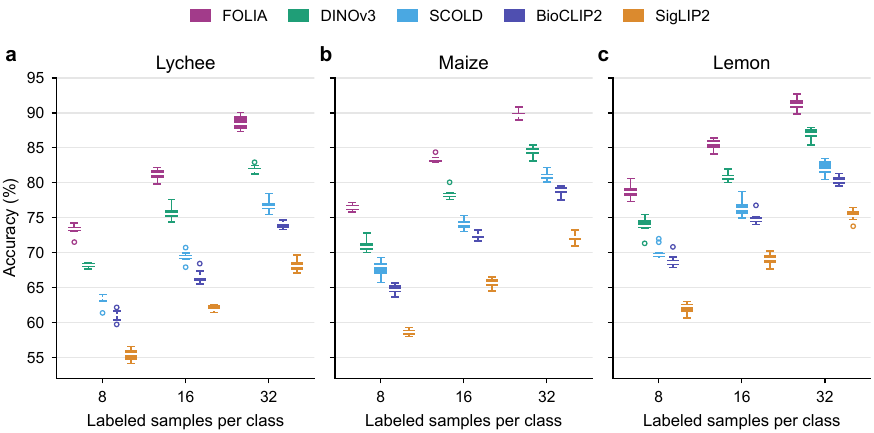}
    \caption{\textbf{Few-shot classification performance across agricultural benchmarks.} Accuracy (\%) distributions for FOLIA and four baseline vision encoders (DINOv3, SCOLD, BioCLIP2, and SigLIP2) on the \textbf{a,} Lychee, \textbf{b,} Maize, and \textbf{c,} Lemon datasets under few-shot linear evaluation. For each dataset, linear classifiers were trained with 8, 16, and 32 labeled samples per class. Box plots summarize performance across ten repeated runs with different sampled training sets, with white center lines indicating medians, boxes indicating the interquartile range, whiskers representing 1.5 times the interquartile range, and points denoting outliers.}
    \label{fig:fewshot}
\end{figure}

Across all three datasets, FOLIA achieved the highest median accuracy at every shot setting (Figure~\ref{fig:fewshot}). With 32 labeled samples per class, its median accuracy reached 88.47\% on Lychee, 89.63\% on Maize, and 91.12\% on Lemon, compared with 81.75\%, 84.56\%, and 86.99\%, respectively, for the second-best model, DINOv3. Accuracy increased monotonically with the number of labeled samples for every model, and FOLIA's advantage was already present in the most label-scarce 8-shot setting, where it reached 73.33\%, 76.45\%, and 78.61\% on Lychee, Maize, and Lemon, respectively, 4.81--5.59 percentage points above DINOv3. Averaged over the three datasets and three shot settings, FOLIA reached a mean accuracy of 83.17\%, compared with 77.91\% for DINOv3 and 73.31\% for SCOLD (Table~\ref{tab:fewshot_metrics}).

The same picture emerged from metrics that weight all classes equally or do not depend on a decision threshold (Table~\ref{tab:fewshot_metrics}). Averaged over the three datasets and three shot settings, FOLIA reached a macro F1 of 81.31\% and a macro AUROC of 97.41\%, compared with 76.20\% and 96.07\% for DINOv3 and 71.19\% and 94.51\% for SCOLD. Macro F1 was 1.71--2.12 percentage points below accuracy for every model, and FOLIA's margin over DINOv3 was nearly the same in macro F1 (5.11 percentage points) as in accuracy (5.26), indicating that its advantage is not concentrated in the majority classes. Macro AUROC was high for all models (91.39--97.41\%) and spanned a narrower range than accuracy (65.41--83.17\%), because it measures how well the classifier ranks the images of each class rather than whether its top prediction is correct; even so, FOLIA's macro AUROC exceeded those of DINOv3 and SCOLD by 1.34 and 2.90 percentage points, respectively.

\begin{table}[!htbp]
    \centering
    \footnotesize
    \caption{Few-shot linear-probe classification performance (\%), averaged over the three datasets (Lychee, Maize, and Lemon) and the three shot settings (8, 16, and 32 labeled samples per class). Accuracy summarizes the distributions in Figure~\ref{fig:fewshot}; macro F1 and macro AUROC (one-vs-rest) are defined in Section~\ref{sec:implementation}. The best performance is highlighted in \textbf{bold}, and the second-best in \textit{italic}.}
    \label{tab:fewshot_metrics}
    \begin{tabular}{@{}l c c c@{}}
        \toprule
        \textbf{Model} & \textbf{Accuracy} & \textbf{Macro F1} & \textbf{Macro AUROC} \\
        \midrule
        SigLIP2~\cite{siglig2}   & 65.41 & 63.58 & 91.39 \\
        BioCLIP2~\cite{bioclip2} & 71.26 & 69.29 & 93.85 \\
        SCOLD~\cite{scold}       & 73.31 & 71.19 & 94.51 \\
        DINOv3~\cite{dinov3}     & \textit{77.91} & \textit{76.20} & \textit{96.07} \\
        FOLIA (Ours)             & \textbf{83.17} & \textbf{81.31} & \textbf{97.41} \\
        \bottomrule
    \end{tabular}
\end{table}

The ranking of the models was also consistent: in all nine dataset--shot combinations, DINOv3 ranked second, followed by SCOLD, BioCLIP2, and SigLIP2 (Figure~\ref{fig:fewshot}). The strong result of the vision-only DINOv3 relative to the vision-language baselines indicates that self-supervised visual pretraining on large and diverse image collections produces features that transfer well to leaf disease classification, whereas contrastive pretraining on generic (SigLIP2) or broad biological (BioCLIP2) image--text data does not automatically yield better visual features. FOLIA, whose vision encoder is initialized from DINOv3 (Table~\ref{tab:phases}) and then pretrained on LeafMD image--text pairs, outperformed DINOv3 in every setting. Because the two encoders share the same architecture and initialization and only FOLIA's was pretrained on LeafMD, this margin (5.26 percentage points in mean accuracy; Table~\ref{tab:fewshot_metrics}) measures what the LeafMD corpus and its pretraining objectives add to the visual representation beyond general visual pretraining. These results show that FOLIA supports not only strong zero-shot transfer but also robust few-shot adaptation under limited annotation budgets, a setting of particular practical relevance for agricultural applications where labeled data are often scarce.

\subsection{Visual Question Answering}
\label{sec:vqa}
Visual question answering (VQA) requires integrating fine-grained visual perception with textual reasoning and domain knowledge, and therefore tests whether a model understands plant diseases beyond recognizing class labels. We evaluated FOLIA on the 609 AgMMU multiple-choice questions (MCQs) of the Disease, Insect/Pest, Species, and Symptom categories, whose questions come from real growers, whose answers are expert-verified, and whose images are independent of LeafMD (Section~\ref{sec:implementation}). FOLIA achieved the highest average accuracy, 84.97\% (Table~\ref{tab:agmmu_mcq_full}), compared with 84.51\% for the strongest proprietary model, GPT-4o-mini, 79.41\% for Gemini~1.5~Pro, and 59.59\% for Claude~3~Haiku. Among the open-source MLLMs, QwenVL3 performed best (78.67\%), followed by LLaVA-OneVision-8B (72.16\%, as reported by AgMMU), InternVL~3.5 (58.63\%), and Gemma~4 (58.45\%); FOLIA exceeded the best of these by 6.30 percentage points. The two small MLLMs, InternVL~3.5-1B and Gemma~4~E4B, scored below the best contrastive model, SigLIP2 (64.83\%), indicating that at this scale a generative decoder does not by itself confer agricultural knowledge. The contrastive vision-language models spanned a wide range, from 46.13\% (BioCLIP2) to 64.83\% (SigLIP2). Contrary to the retrieval results, the general-purpose SigLIP2 (64.83\%) and OpenAI-CLIP (56.56\%) outperformed all three domain-specific models, and SCOLD (55.09\%) exceeded only EVA-CLIP (53.45\%) among the general-purpose models, with AgriCLIP (49.72\%) and BioCLIP2 (46.13\%) lowest, probably because AgMMU covers many plant, weed, and insect species and management contexts that lie outside the narrower pretraining domains of these models; even the best contrastive model, SigLIP2, trailed FOLIA by 20.14 percentage points, and SCOLD trailed it by 29.88. The 95\% confidence intervals of FOLIA (82.11--87.83\%) and GPT-4o-mini (81.64--87.38\%) overlap almost entirely, and their 0.46-percentage-point difference is not statistically significant (95\% CI, $-3.60$ to 4.51; $P = 0.83$), so we interpret FOLIA as performing on par with the strongest proprietary model rather than surpassing it. In contrast, FOLIA's 6.30-percentage-point advantage over the best open-source MLLM, QwenVL3, is statistically significant (95\% CI, 1.96 to 10.64; $P = 0.004$).

At the category level, FOLIA achieved the highest accuracy on Disease (80.71\%) and Symptom (88.83\%), exceeding GPT-4o-mini by 2.85 and 4.47 percentage points, respectively. It ranked second on Insect/Pest (84.03\% vs.\ 85.42\%) and Species (86.30\% vs.\ 90.41\%), behind GPT-4o-mini in both cases, possibly because AgMMU covers a much wider range of plant and insect species than the 39 crops in LeafMD. The category profiles of the baselines differed by model type. For the general-purpose contrastive models, Species was the easiest category (69.18--78.08\%) and Disease the hardest (39.29--57.14\%), consistent with web-scale pretraining that teaches species names but little about plant pathology; BioCLIP2 showed the same pattern most strongly, reaching 72.60\% on Species but only chance level (25.00\%) on Disease. The small MLLMs instead found Insect/Pest hardest (41.67\% for InternVL~3.5 and 47.22\% for Gemma~4). Disease was also the category with FOLIA's largest margin over the open-source MLLMs (8.57 percentage points above QwenVL3). FOLIA was the only model whose accuracy exceeded 80\% in all four categories, and its accuracy varied by 8.12 percentage points across categories, less than for GPT-4o-mini (12.55) and the open-source MLLMs (11.10--36.54). These results indicate that FOLIA has a particular advantage on visually grounded agricultural understanding and can match or surpass both leading open-source MLLMs and proprietary general-purpose systems on a knowledge-intensive agricultural benchmark.

\begin{table}[!htbp]
    \centering
    \footnotesize
    \caption{Zero-shot VQA performance (accuracy, \%) on the AgMMU multiple-choice questions. Average is the unweighted mean over the four categories, and 95\% CI is its 95\% confidence interval, computed from the binomial standard errors of the four category accuracies (Section~\ref{sec:implementation}). The best performance is highlighted in \textbf{bold}, and the second-best in \textit{italic}. Results for models marked with an asterisk (*) are taken from the original AgMMU evaluation~\cite{agmmu} and re-averaged over the four categories evaluated here.}
    \label{tab:agmmu_mcq_full}
    \begin{tabular}{@{}l cccccc@{}}
        \toprule
        \multirow{2}{*}{\textbf{Model}} & \multicolumn{6}{c}{\textbf{AgMMU-MCQs}} \\
        \cmidrule(l){2-7}
        & \textbf{Disease} & \textbf{Insect/Pest} & \textbf{Species} & \textbf{Symptom} & \textbf{Average} & \textbf{95\% CI} \\
        \midrule
        GPT-4o-mini~\cite{gpt4o}* & \textit{77.86} & \textbf{85.42} & \textbf{90.41} & \textit{84.36} & \textit{84.51} & 81.64--87.38 \\
        Gemini 1.5 Pro~\cite{gemini}* & 76.43 & 81.25 & 82.88 & 77.09 & 79.41 & 76.20--82.63 \\
        Claude 3 Haiku~\cite{claude}* & 62.14 & 71.53 & 52.74 & 51.96 & 59.59 & 55.73--63.45 \\
        \midrule
        QwenVL3~\cite{qwen3} & 72.14 & 78.47 & 80.82 & 83.24 & 78.67 & 75.40--81.94 \\
        LLaVA-OneVision-8B~\cite{agmmu}* & 65.71 & 72.92 & 71.23 & 78.77 & 72.16 & 68.59--75.73 \\
        InternVL 3.5~\cite{internvl3} & 56.43 & 41.67 & 58.22 & 78.21 & 58.63 & 54.82--62.45 \\
        Gemma 4~\cite{deepmindXXXXgemma} & 55.71 & 47.22 & 58.22 & 72.63 & 58.45 & 54.57--62.33 \\
        \midrule
        SigLIP2~\cite{siglig2} & 57.14 & 61.81 & 70.55 & 69.83 & 64.83 & 61.04--68.62 \\
        EVA-CLIP~\cite{evalip} & 39.29 & 47.22 & 69.18 & 58.10 & 53.45 & 49.57--57.32 \\
        OpenAI-CLIP & 42.14 & 47.92 & 78.08 & 58.10 & 56.56 & 52.76--60.36 \\
        BioCLIP2~\cite{bioclip2} & 25.00 & 44.44 & 72.60 & 42.46 & 46.13 & 42.40--49.85 \\
       SCOLD~\cite{scold} & 50.00 & 54.17 & 57.53 & 58.66 & 55.09 & 51.13--59.05 \\
        AgriCLIP~\cite{agriclip} & 45.00 & 50.00 & 51.37 & 52.51 & 49.72 & 45.74--53.70 \\
        \midrule
        FOLIA (Ours) & \textbf{80.71} & \textit{84.03} & \textit{86.30} & \textbf{88.83} & \textbf{84.97} & 82.11--87.83 \\
        \bottomrule
    \end{tabular}
\end{table}

\subsection{Leaf Disease Detection}
\label{sec:detection}
We next evaluated whether FOLIA's visual representation transfers to disease-symptom localization, that is, detecting and classifying lesions on each leaf with bounding boxes on Durian, PriBeL, and Potato. This is a vision-only task: YOLOv8 detectors that differ only in their backbone initialization (FOLIA, DINOv3, SCOLD, BioCLIP2, or SigLIP2) receive the RGB image alone, without the text encoder or the EDG module (Section~\ref{sec:implementation}).

\begin{table}[!htbp]
\centering
\footnotesize
\caption{\textbf{Object detection performance under the YOLOv8 backbone comparison setting.} Mean average precision at an IoU threshold of 0.5 (mAP@0.5, \%) of YOLOv8 detectors on the Durian, PriBeL, and Potato datasets with different pretrained visual backbones. All models were evaluated under the same detection framework, with identical detector architecture, training protocol, and evaluation setting, while varying only the backbone initialization. The best performance is highlighted in \textbf{bold}.}
\label{tab:detection_performance}
\begin{tabular}{@{}lcccc@{}}
\toprule
\textbf{Vision Backbone} & \textbf{Durian} & \textbf{PriBeL} & \textbf{Potato} & \textbf{Mean} \\
\midrule
DINOv3~\cite{dinov3} & 85.20 & 89.50 & 87.80 & 87.50 \\
SCOLD~\cite{scold} & 82.10 & 86.30 & 84.50 & 84.30 \\
BioCLIP2~\cite{bioclip2} & 80.40 & 85.10 & 83.20 & 82.90 \\
SigLIP2~\cite{siglig2} & 78.90 & 81.40 & 79.60 & 79.97 \\
\textbf{FOLIA (Ours)} & \textbf{88.50} & \textbf{92.10} & \textbf{90.30} & \textbf{90.30} \\
\bottomrule
\end{tabular}
\end{table}

FOLIA achieved the best performance on all three detection benchmarks, with mAP@0.5 of 88.50\% on Durian, 92.10\% on PriBeL, and 90.30\% on Potato, and a mean mAP@0.5 of 90.30\% (Table~\ref{tab:detection_performance}). The vision-only DINOv3 was the strongest baseline, with a mean mAP@0.5 of 87.50\%, followed by the vision-language models SCOLD (84.30\%), BioCLIP2 (82.90\%), and SigLIP2 (79.97\%). FOLIA outperformed DINOv3 on every dataset, by 3.30, 2.60, and 2.50 percentage points on Durian, PriBeL, and Potato, respectively. As in few-shot classification, DINOv3 outperformed all vision-language baselines, yet FOLIA, which is initialized from DINOv3 and further pretrained with dense symptom grounding on LeafMD, improved upon it, indicating that its domain-specific vision-language pretraining strengthens the visual features needed for localization. These findings demonstrate that FOLIA supports robust transfer not only to retrieval and classification, but also to localization-sensitive agricultural vision tasks.

\subsection{Qualitative Comparison}
\label{sec:qualitative}
\begin{figure}[!htbp]
    \centering
    \includegraphics[width=\linewidth]{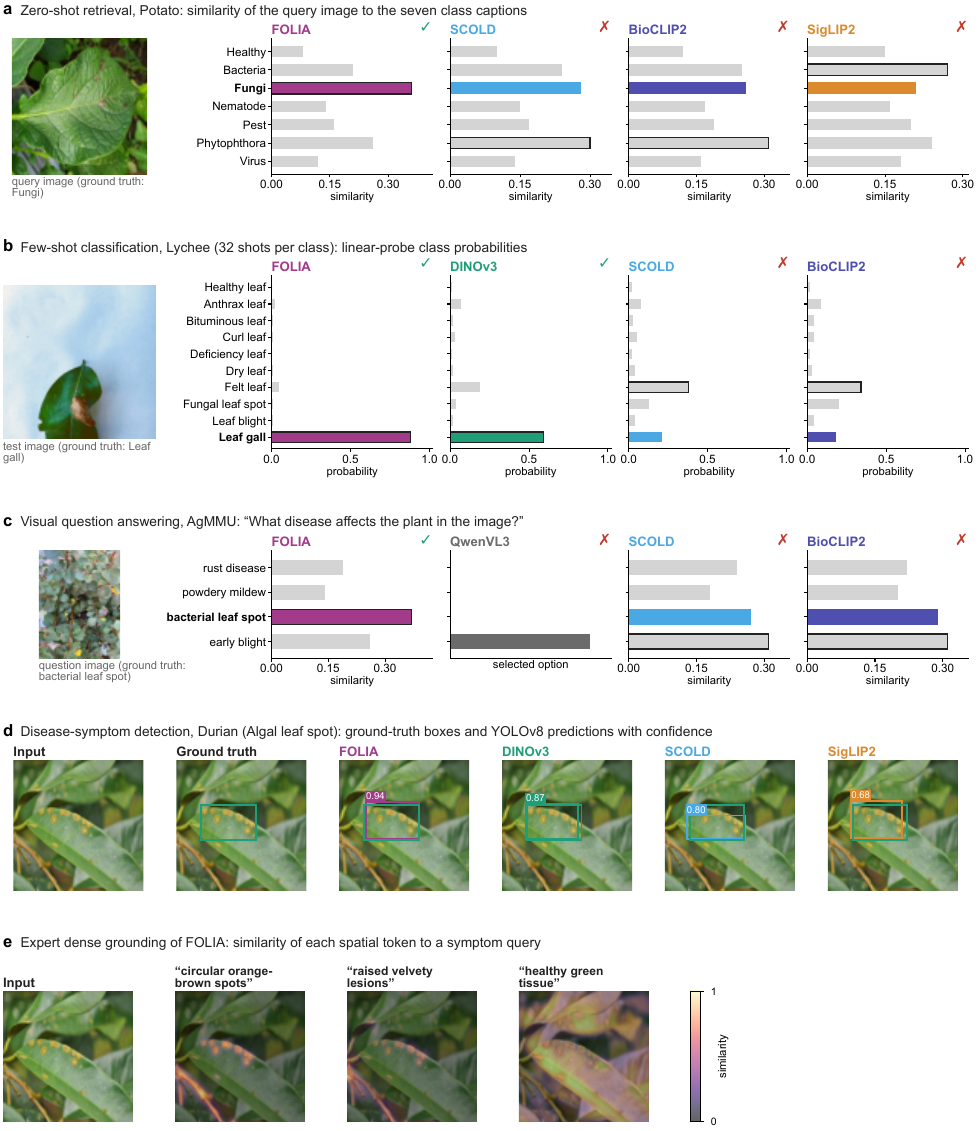}
    \caption{\textbf{Example predictions of FOLIA and baseline models on the four downstream tasks, and FOLIA's dense symptom grounding.} \textbf{a,} Zero-shot retrieval on Potato: cosine similarity between the query image and the caption of each of the seven classes, for FOLIA and the three strongest retrieval baselines. In \textbf{a--c}, the bar of the ground-truth class (bold label) is drawn in the model's color, the highest-scoring candidate is outlined in black, and a check or cross mark indicates whether it is correct. \textbf{b,} Few-shot classification on Lychee with 32 labeled samples per class: class probabilities of the linear probe trained on each model's frozen features for a held-out test image. \textbf{c,} Visual question answering on AgMMU (question 763586): similarity between the question image and each of the four answer options for the contrastive models, and the option selected by the generative QwenVL3. \textbf{d,} Disease-symptom detection on Durian: ground-truth boxes (green) and the boxes predicted by YOLOv8 with each backbone, with their confidence scores. \textbf{e,} Expert dense grounding of FOLIA on the same Durian image: similarity of each spatial token to three symptom queries, overlaid on the image; brighter regions are more similar to the query. The images are taken from the public releases of the Potato~\cite{potato}, Lychee, AgMMU~\cite{agmmu}, and Durian~\cite{durian} datasets.}
    \label{fig:qualitative}
\end{figure}

Qualitative comparisons across the four downstream tasks illustrate how FOLIA's aggregate gains translate into sharper cross-modal and spatial discrimination (Figure~\ref{fig:qualitative}). In zero-shot retrieval on Potato (Figure~\ref{fig:qualitative}a), FOLIA assigns the highest similarity to the ground-truth class, Fungi (0.36, against 0.26 for the runner-up, Phytophthora), whereas SCOLD and BioCLIP2 rank Phytophthora first and SigLIP2 ranks Bacteria first, confusing disorders with overlapping foliar symptoms. In 32-shot classification on Lychee (Figure~\ref{fig:qualitative}b), the linear probe on FOLIA features assigns a probability of 0.88 to the ground-truth class, Leaf gall, compared with 0.59 for DINOv3, while SCOLD and BioCLIP2 place most of their probability on the morphologically similar Felt leaf (0.38 and 0.34). On the AgMMU question (Figure~\ref{fig:qualitative}c), FOLIA distinguishes bacterial leaf spot from the visually similar necrotic lesions of early blight (0.37 vs.\ 0.26), whereas QwenVL3, SCOLD, and BioCLIP2 all select early blight. In detection on Durian (Figure~\ref{fig:qualitative}d), the YOLOv8 detector with the FOLIA backbone localizes the cluster of algal leaf spot lesions with a confidence of 0.94, compared with 0.87 for DINOv3, 0.80 for SCOLD, and 0.68 for SigLIP2, whose box also drifts furthest from the ground truth. Finally, the expert dense grounding maps (Figure~\ref{fig:qualitative}e) show that FOLIA routes the symptom queries ``circular orange-brown spots'' and ``raised velvety lesions'' onto the diseased regions, while ``healthy green tissue'' maps onto the unaffected lamina.

\subsection{Ablation Study}
\label{sec:ablation}
To assess the efficacy of key design choices in FOLIA, we conducted ablation experiments on three aspects: (1) the progression from the baseline SCOLD to FOLIA, (2) the effectiveness of the model architectures, and (3) the impact of pretraining phases. All experiments follow the same setup described in Section~\ref{sec:implementation}. For each task, we report the aggregate metric (\%) from the corresponding main experiment: the average Recall@1 over the nine retrieval datasets (MR), the average AgMMU accuracy (VQA), the mean mAP@0.5 over the three detection datasets (OD), and the mean accuracy over the three few-shot datasets and three shot settings (FS).

\begin{figure}[!htbp]
    \centering
    \includegraphics[width=1\linewidth]{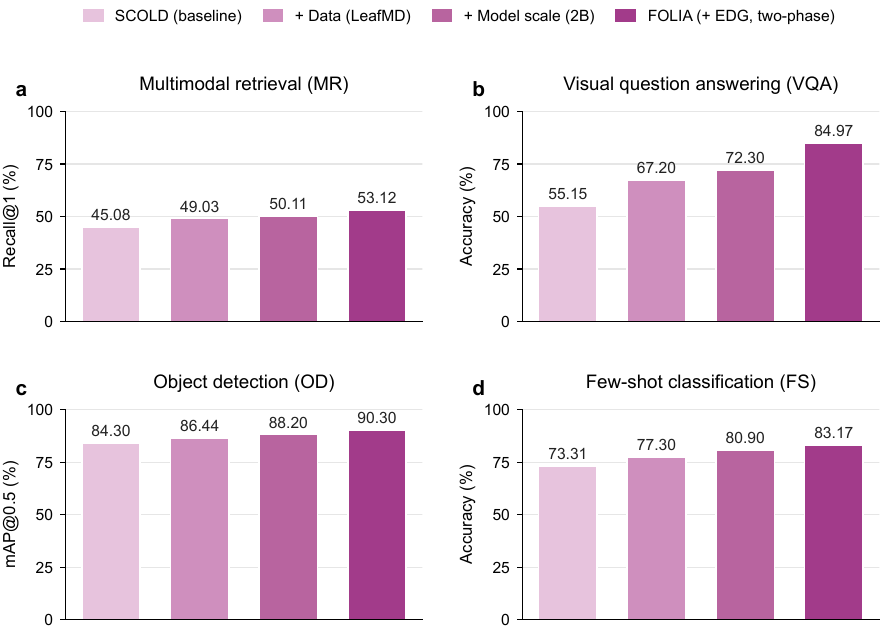}
    \caption{\textbf{Ablation of data, scale, and architecture from SCOLD to FOLIA across multi‑task leaf‑disease benchmarks.} \textbf{a--d,} Performance on multimodal retrieval (MR), visual question answering (VQA), object detection (OD) and few‑shot classification (FS), respectively, when starting from the SCOLD foundation model (171M parameters, pretrained on approximately 130,000 LeafNet image--text pairs) and progressively increasing the pretraining data to the 268,759 LeafMD pairs, enlarging the model to approximately 2B parameters, and finally adding the EDG router and the two-phase curriculum of FOLIA. Metrics are Recall@1 (MR), accuracy (VQA and FS), and mAP@0.5 (OD), all in \%.}
    \label{fig:scold_to_folia}
\end{figure}

\noindent \textbf{From SCOLD to FOLIA.} 
To trace how FOLIA evolves from its predecessor SCOLD~\cite{scold}, we scaled the training data and then the model, and evaluated each step on MR, VQA, OD, and FS (Figure~\ref{fig:scold_to_folia}). SCOLD (171M parameters, pretrained on approximately 130,000 LeafNet image--text pairs; Section~\ref{sec:intro}) already surpasses generic vision--language encoders on agricultural benchmarks but leaves substantial headroom, particularly on VQA (55.09\%). Expanding the pretraining corpus to the full LeafMD dataset (268,759 pairs) while keeping SCOLD's architecture and its original objective (a softmax contrastive loss with contextual soft targets) fixed (+Data scale) improved every task, most strongly VQA (+12.11 percentage points), indicating that broader and more descriptive supervision primarily enriches the semantic structure of the representation. Scaling the model to FOLIA's 2B dual encoder (the DINOv3-initialized ViT-L/16 and the frozen BioGPT-Large), still trained with SCOLD's objective and without the EDG module (+Model scale), gave smaller but consistent gains. Finally, replacing the objective with the soft-target sigmoid loss and adding the EDG module and the two-phase curriculum (the full FOLIA setting) produced the largest single step on VQA (+12.67 percentage points), for total gains over SCOLD of +8.04 (MR), +29.88 (VQA), +6.00 (OD), and +9.86 (FS) percentage points. Dense symptom grounding and soft-target alignment are therefore most beneficial for multimodal reasoning, while the parallel gains on OD and FS show that the same design also sharpens localization and sample-efficient transfer. The configurations of Table~\ref{tab:model_arch} start from this 2B model but use the sigmoid loss of Section~\ref{sec:ssl} with hard or soft targets, which is why the +Model scale variant and the wo EDG \& soft targets configuration are different models despite sharing the backbone and the data.

\noindent \textbf{Model Architectures.} To disentangle the contributions of the EDG module and the soft targets, we trained three reduced configurations with all other settings fixed (Table~\ref{tab:model_arch}): \emph{wo EDG} removes the EDG module and $\mathcal{L}_{\text{EDG}}$, so the vision encoder and the projection heads are trained with $\mathcal{L}_{\text{SSL}}$ alone; \emph{wo soft targets} keeps the EDG module but replaces the soft targets of Eq.~\ref{eq:soft_target} with hard one-hot targets ($y_{i,j} = 1$ only for $i = j$); and \emph{wo EDG \& soft targets} does both, which reduces the model to standard pairwise sigmoid contrastive pretraining on globally pooled features. Removing both components lowers performance on every task, most sharply on OD and VQA, where a globally pooled encoder struggles to localize lesions and to align visual evidence with textual queries. The two components have complementary effects: reintroducing the EDG router alone (wo soft targets) mainly recovers FS and VQA (+4.99 and +4.82 percentage points over the lower bound), whereas reintroducing the soft targets alone (wo EDG) mainly recovers OD (+6.12 percentage points). Because few-shot classification and detection use the image encoder alone (Section~\ref{sec:architecture}), these effects reflect how each component shapes the encoder weights during pretraining, not any use of the router at inference. Combining both components gives the best result on every task, and on VQA the full model (84.97\%) exceeds both single-component configurations (75.13\% and 72.13\%) by far more than the sum of their individual gains, revealing a synergistic rather than additive interaction. On MR and FS, however, the full model improves on wo soft targets by only 0.24 and 0.06 percentage points, so the joint benefit rests mainly on VQA and OD.

\begin{table}[!htbp]
\centering
\footnotesize
\caption{\textbf{Impact of architectural and training components on multi-task performance.}
Ablation results (\%) on multimodal retrieval (MR, Recall@1), visual question answering (VQA, accuracy), object detection (OD, mAP@0.5), and few-shot classification (FS, accuracy) when removing the EDG router, replacing the soft targets of Eq.~\ref{eq:soft_target} with hard one-hot targets, or both. The full model achieves the best performance on every task.}
\label{tab:model_arch}
\begin{tabular}{@{}lcccc@{}}
\toprule
\textbf{Model Configuration} & \textbf{MR} & \textbf{VQA} & \textbf{OD} & \textbf{FS} \\
\midrule
wo EDG \& soft targets & 49.11 & 70.31 & 80.99 & 78.12 \\
wo EDG        & 52.33 & 72.13 & 87.11 & 81.13 \\
wo soft targets & 52.88 & 75.13 & 83.22 & 83.11 \\
\midrule
FOLIA         & \textbf{53.12} & \textbf{84.97} & \textbf{90.30} & \textbf{83.17} \\
\bottomrule
\end{tabular}
\end{table}

\noindent \textbf{Pretraining Phases.} We next examine how FOLIA's two-phase pretraining on LeafMD (Section~\ref{sec:curriculum}) contributes to its final performance. All variants are trained on the same 268,759 image--text pairs, ensuring that changes in performance arise solely from differences in the optimization schedule. In the full configuration, FOLIA is optimized in two phases: an initial global contrastive phase (Phase I) followed by a dense grounding phase (Phase II) that refines patch-level expert assignments while retaining the soft-target sigmoid objective. To assess the importance of Phase II, an ablated model was trained with Phase I only (Table~\ref{tab:model_arch_stage}). This model differs from the wo EDG configuration of Table~\ref{tab:model_arch} in its schedule: wo EDG keeps $\mathcal{L}_{\text{SSL}}$ through both phases (70 epochs) without the EDG module, whereas wo Phase II stops after the 50 epochs of Phase I. Removing Phase~II reduces MR, VQA, and OD from 53.12\%, 84.97\%, and 90.30\% to 50.89\%, 73.12\%, and 83.33\%, respectively, while leaving FS essentially unchanged (83.13\% vs.\ 83.17\%). These results indicate that the dense grounding stage is particularly important for cross‑modal retrieval, question answering, and lesion detection, where precise localization and symptom grounding are critical, whereas few-shot classification benefits primarily from the global representations learned in Phase~I.

\begin{table}[!htbp]
\centering
\footnotesize
\caption{\textbf{Impact of the two-phase pretraining curriculum on multi-task performance.}
Ablation results (\%) on multimodal retrieval (MR, Recall@1), visual question answering (VQA, accuracy), object detection (OD, mAP@0.5), and few-shot classification (FS, accuracy) when FOLIA is trained with Phase~I only, without the Phase~II dense grounding stage.}
\label{tab:model_arch_stage}
\begin{tabular}{@{}lcccc@{}}
\toprule
\textbf{Model Configuration} & \textbf{MR} & \textbf{VQA} & \textbf{OD} & \textbf{FS} \\
\midrule
wo Phase II & 50.89 & 73.12 & 83.33 & 83.13 \\
\midrule
FOLIA       & \textbf{53.12} & \textbf{84.97} & \textbf{90.30} & \textbf{83.17} \\
\bottomrule
\end{tabular}
\end{table}

\section{Discussion}
\label{sec:discussion}
This work presents FOLIA, a vision-language foundation model for plant disease image analysis. The model was pretrained on the LeafMD dataset of 268,759 plant leaf image--text pairs spanning 39 crops and 195 disease and healthy classes. The results show that a domain‑specialized vision–language foundation model can serve as a single, versatile backbone for plant disease analysis, rather than a collection of task‑specific networks. Across retrieval, question answering, detection, and few-shot classification tasks, FOLIA achieves consistently strong performance, indicating that a unified representation can simultaneously support semantic reasoning of symptoms and precise lesion localization. These results matter for practical decision-support systems, in which practitioners need accurate predictions on real-world images with little or no task-specific fine-tuning.

Compared with conventional foundation models trained on generic web data, FOLIA underscores the importance of tightly coupling architecture and domain supervision, rather than relying on scale alone. General-purpose MLLMs excel in open-ended reasoning but conflate visually similar disease symptoms, as reflected in their accuracy on the Disease category of AgMMU, the category in which FOLIA's margin over them is largest (Section~\ref{sec:vqa}). The advantages of FOLIA are most evident in settings where generic reasoning breaks down, particularly for tasks requiring fine-grained discrimination within a single biological domain, such as distinguishing nutrient deficiencies from early fungal infection, or linking subtle chlorotic patterns to specific pathogens. Even relative to existing domain-specific vision-language models such as AgriCLIP~\cite{agriclip}, BioCLIP2~\cite{bioclip2}, and SCOLD~\cite{scold}, FOLIA further narrows the gap between ``foundation'' and ``practice'' readiness by offering stronger zero-shot and few-shot transfer across heterogeneous, in-the-wild datasets. This progression from conventional agricultural models to FOLIA also demonstrates that effective scaling should be guided by domain structure rather than parameter growth alone. Expanding the pretraining corpus with additional crops, diseases, and richer descriptions broadens the model's semantic coverage, while increased capacity enables it to capture this diversity without sacrificing fine-grained distinctions.

Our results also demonstrate how vision-only and vision-language pretraining compare for plant disease analysis. On the two tasks that use only the image encoder, few-shot classification and detection, the vision-only DINOv3 was the strongest baseline and outperformed every vision-language baseline, including the domain-specific SCOLD and BioCLIP2 (Sections~\ref{sec:fewshot} and~\ref{sec:detection}). In detection, for example, DINOv3 reached a mean mAP@0.5 of 87.50\%, compared with 84.30\% for SCOLD and 79.97\% for SigLIP2. Image--text alignment on generic or loosely related data therefore does not by itself produce better visual features than large-scale self-supervised visual pretraining. At the same time, vision-only models cannot perform retrieval or VQA at all, because they have no text encoder. FOLIA combines the strengths of both approaches: its vision encoder is initialized from DINOv3 and then pretrained on expert-curated image--text pairs with dense symptom grounding. It outperformed DINOv3 on every few-shot and detection benchmark (by 2.80 percentage points in mean mAP@0.5) while also achieving the best retrieval and VQA results among all models evaluated. This suggests that domain-specific language supervision, when built on a strong visual initialization, adds diagnostic information to the visual representation rather than trading visual quality for multimodal capability.

Beyond strong predictive performance, FOLIA offers a pathway toward more robust and practical agricultural AI. Its performance with few labeled samples suggests that future deployments may only require modest amounts of data from new regions, crops, or diseases, reducing dependence on costly field-annotation campaigns. Its dense grounding mechanism also opens opportunities for tighter integration with agronomic workflows, for example, by highlighting lesion regions for human inspection or by linking model outputs to structured biological symptoms and treatment guidelines. More broadly, FOLIA's two-phase pretraining curriculum, which progresses from coarse cross-modal alignment to fine-grained localized grounding, may provide a framework for other scientific domains where complex imagery can be combined with rich textual descriptions, including pathology, entomology, or ecology.

This study has several limitations. First, FOLIA is trained exclusively on leaf‑level RGB images paired with text descriptions of plant pathology, leaving canopy‑level views and multispectral measurements unmodeled. Consequently, the model may overlook stress signatures that only emerge at larger spatial scales or beyond the visible spectrum. Second, the full model has about 2B parameters, most of them in the frozen BioGPT-Large text encoder that retrieval and VQA require; although the image-only tasks need only the 300M vision encoder, the complete vision--language model still exceeds the memory and compute budgets of resource-constrained edge devices under field conditions. Third, although LeafMD is larger and more diverse than existing datasets, it remains curated and does not fully cover rare diseases, mixed stresses, or all geographic regions. This can introduce biases and lead to unexpected failure modes under strong distribution shifts. Lastly, because LeafMD provides caption-level supervision only, FOLIA's dense symptom grounding is learned from pseudo-labels and could not be evaluated directly against pixel-level annotations. Because the positive set of each query is chosen from the tokens that are already most similar to it and then pulled closer, this self-labeling can reinforce early mistakes (confirmation bias); the stop-gradient on the similarity map, the small positive set, and the initialization from the Phase~I alignment limit this risk but do not remove it. We also did not analyze the routing weights of the experts, so we make no claim that individual experts specialize in particular symptom types. We outline directions to address these limitations in Section~\ref{sec:future}.

\section{Future Work}
\label{sec:future}
Several directions could extend FOLIA and address the limitations above. First, pretraining could be expanded beyond leaf-level RGB images to canopy-level and UAV imagery, multispectral and hyperspectral measurements, and image time series, allowing the model to capture stress signatures at larger spatial scales or beyond the visible spectrum and to track disease progression over time. Second, quantization, knowledge distillation into lighter-weight student encoders, and replacing BioGPT-Large with a smaller text encoder could make the complete model deployable on smartphones and edge devices used in the field. Third, future data collection should prioritize rare diseases, mixed infections, abiotic stresses, and underrepresented regions, and should be accompanied by stress-testing protocols and uncertainty-aware evaluation, such as calibrated confidence and the option to abstain, to characterize and mitigate failure modes under distribution shift. Fourth, collecting pixel- or region-level symptom annotations would allow FOLIA's dense grounding to be evaluated and supervised directly and would support downstream tasks such as lesion segmentation and disease severity estimation. Fifth, coupling FOLIA's grounded visual representation with a language-model decoder could enable open-ended diagnostic answers, such as AgMMU's open-ended questions and management recommendations, together with explanations that point to the image regions supporting each diagnosis. Finally, prospective field validation with plant pathologists and growers is needed to measure how FOLIA affects diagnostic accuracy and management decisions under real deployment conditions.

\section{Conclusion}
In this work, we introduce FOLIA, a vision–language foundation model for plant disease image analysis across multiple multimodal tasks. By combining a dense mixture-of-experts router with soft-target sigmoid contrastive learning, FOLIA moves beyond purely global alignment and learns representations that are both semantically rich and spatially precise. This design allows a single model to reason over complex symptom descriptions while grounding that reasoning in localized visual evidence on leaf images. With minimal or no further fine-tuning, FOLIA achieves the best performance in 16 of 19 evaluation settings across 12 agricultural benchmark datasets, outperforming conventional general-purpose, domain-specific, and vision-only foundation models across zero-shot multimodal retrieval, visual question answering, few-shot image classification, and object detection. Notably, FOLIA unifies plant disease understanding and fine-grained lesion detection within a single framework, addressing a key integration gap that has limited prior agricultural vision-language models. By effectively combining complementary information from in-the-wild plant images with detailed, multi-layered symptom descriptions, FOLIA addresses the limitations of traditional contrastive learning, offering a robust and promising tool for improving diagnostic accuracy and reliability in real-world plant disease management. Looking forward, extending FOLIA beyond leaf images to broader sensing modalities, developing lighter, deployment-friendly variants, and systematically addressing dataset coverage and bias will be important steps toward robust, field-ready crop health assistants.

\section*{Declaration of generative AI and AI-assisted technologies in the writing process}

During the preparation of this work the authors used Claude Opus 5.5 and Grammarly Pro in order to improve the readability and
language of the manuscript. After using these tools, the authors reviewed and edited the content as needed and take full
responsibility for the content of the published article.

\section*{CRediT authorship contribution statement}

\textbf{Khang Nguyen Quoc}: Conceptualization, Data curation, Formal analysis, Investigation, Methodology, Software, Visualization, Writing – original draft.
\textbf{Trang V. Nguyen}: Data curation, Formal analysis, Investigation, Visualization, Writing – original draft.
\textbf{Luyl-Da Quach}: Methodology, Project administration, Supervision, Validation, Writing – review \& editing.
\textbf{David Harwath}: Methodology, Supervision, Validation, Writing – review \& editing.
\textbf{Phuong D. Dao}: Funding acquisition, Methodology, Project administration, Supervision, Validation, Writing – review \& editing.

\section*{Declaration of competing interest}
The authors declare that they have no known competing financial interests or personal relationships that could have influenced the work reported in this paper.

\section*{Data availability}
The LeafMD dataset used to pretrain FOLIA is described in \cite{Nguyen2026} and is publicly available on Hugging Face (\url{https://doi.org/10.57967/hf/10895}). All downstream benchmark datasets used for evaluation are publicly available from the original sources cited in Table~\ref{tab:benchmark}. The FOLIA code and model weights will be released upon acceptance.

\section*{Acknowledgment}
This research was supported by the Hyundai Motor Chung Mong-Koo Foundation Global Scholarship (GSS-25-02120). The project was also supported by Dr. Phuong D. Dao's start-up fund provided by The University of Texas at Austin.

\FloatBarrier
\appendix
\setcounter{table}{0}
\setcounter{figure}{0}
\section{Benchmark Dataset Details and Class Distributions}
\label{app:distribution}

Table~\ref{tab:benchmark_details} summarizes where and how the images of each benchmark dataset were collected, and Table~\ref{tab:class_distribution} lists the number and percentage of images in each class. All counts refer to the original images; several of the datasets are also distributed with augmented copies, which we did not use. Per-class counts were taken from the original publications and repository descriptions; for Lychee and AD, whose authors report only the total number of images, we counted the images in each class folder of the public release. For Maize, we used the 799 images that carry annotations in the public release (of 1,000 raw images).

\begin{table}[!htbp]
    \centering
    \footnotesize
    \caption{Collection details of the benchmark datasets. Label type is the kind of class label (for AgMMU, the question category). Max/min is the ratio of the number of images in the largest class to that in the smallest class (for AgMMU, of multiple-choice questions in the largest and smallest of the four evaluated categories); a ratio of 1.00 indicates equal class sizes.}
    \label{tab:benchmark_details}
    \setlength{\tabcolsep}{4pt}
    \begin{tabular}{@{}l >{\raggedright\arraybackslash}p{2.0cm} >{\raggedright\arraybackslash}p{4.6cm} >{\raggedright\arraybackslash}p{4.3cm} r@{}}
        \toprule
        \textbf{Dataset} & \textbf{Label type} & \textbf{Collection site (period)} & \textbf{Capture setting} & \textbf{Max/min} \\
        \midrule
        Grape~\cite{grape}      & Disease & Four vineyards in the Douro and Vinho Verde regions, Portugal (2024--2025) & On site; smartphone; natural daylight & 1.13 \\
        Lemon~\cite{lemon}      & Disease & Melandaha, Jamalpur, Bangladesh (Jul--Sep 2024) & On site; smartphone & 2.10 \\
        Lychee                  & Disease & Jamalpur and Munshiganj, Bangladesh (Jun--Dec 2024) & Field surveys; two smartphones; varied lighting & 5.11 \\
        Maize                   & Disease & Collected in maize-growing regions of Bangladesh (Mendeley Data) & Controlled: single leaves on a uniform white background, photographed outdoors under natural light & 2.02 \\
        Mandarin~\cite{madarin} & Variety (healthy leaves) & Nurseries in Natore, Bangladesh (Dec 2023--Jan 2024) & Nursery-grown trees & 1.48 \\
        Durian~\cite{durian}    & Disease & Binh Phuoc and Tien Giang, Vietnam (Jan 2025) & On site; various angles and weather conditions & 1.22 \\
        PriBeL~\cite{pribel}    & Leaf condition & Betel farms in Maharashtra, India & Mixed: 907 field and 893 controlled-environment images & 1.31 \\
        Cotton~\cite{cotton}    & Disease & Cotton garden of Sher-e-Bangla Agricultural University, Dhaka, Bangladesh & On site; four smartphones & 1.95 \\
        BDMANGO~\cite{bdmango}  & Variety & Two sites in Dhaka, Bangladesh & Leaves on a white background; two smartphones & 1.39 \\
        Potato~\cite{potato}    & Pathogen group & Magelang and Wonosobo, Central Java, Indonesia (Aug 2023) & Uncontrolled field environment; several smartphones & 11.00 \\
        AgMMU~\cite{agmmu}      & Question type & Questions submitted by growers to US Cooperative Extension experts (2013--2024) & Photos taken by growers & 1.28 \\
        AD~\cite{ad}            & Disease & Commercial greenhouse, Abu Dhabi, United Arab Emirates (2025) & Greenhouse; smartphone & 26.45 \\
        \bottomrule
    \end{tabular}
\end{table}

\begin{table}[!htbp]
    \centering
    \footnotesize
    \caption{Class distribution of the benchmark datasets. The total number of images in each dataset is given in parentheses below its name. Images is the number of original (non-augmented) images in each class, and Share is its percentage (\%) of the dataset. For Durian, PriBeL, and Potato, which are also used for detection, the counts are images rather than bounding boxes. $^\dagger$For AgMMU, the number of multiple-choice questions in each of the four evaluated categories, which together contain 1{,}271 images; the excluded Management category contains 163 questions.}
    \label{tab:class_distribution}
    \setlength{\tabcolsep}{4pt}
        \begin{tabular}[t]{@{}l l r r@{}}
            \toprule
            \textbf{Dataset} & \textbf{Class} & \textbf{Images} & \makecell[r]{\textbf{Share}\\\textbf{(\%)}} \\
            \midrule
            \multirow{5}{*}{\makecell[l]{Grape\\(5{,}267)}} & Healthy & 1{,}122 & 21.30 \\
             & Downy mildew & 1{,}006 & 19.10 \\
             & Erineum mite & 1{,}013 & 19.23 \\
             & Esca complex & 1{,}000 & 18.99 \\
             & Powdery mildew & 1{,}126 & 21.38 \\
            \midrule
            \multirow{9}{*}{\makecell[l]{Lemon\\(1{,}354)}} & Healthy leaf & 210 & 15.51 \\
             & Anthracnose & 100 & 7.39 \\
             & Bacterial blight & 105 & 7.75 \\
             & Citrus canker & 178 & 13.15 \\
             & Curl virus & 115 & 8.49 \\
             & Deficiency leaf & 193 & 14.25 \\
             & Dry leaf & 186 & 13.74 \\
             & Sooty mould & 153 & 11.30 \\
             & Spider mites & 114 & 8.42 \\
            \midrule
            \multirow{10}{*}{\makecell[l]{Lychee\\(3{,}768)}} & Healthy leaf & 628 & 16.67 \\
             & Anthrax leaf & 148 & 3.93 \\
             & Bituminous leaf & 138 & 3.66 \\
             & Curl leaf & 180 & 4.78 \\
             & Deficiency leaf & 123 & 3.26 \\
             & Dry leaf & 381 & 10.11 \\
             & Felt leaf & 382 & 10.14 \\
             & Fungal leaf spot & 574 & 15.23 \\
             & Leaf blight & 592 & 15.71 \\
             & Leaf gall & 622 & 16.51 \\
            \midrule
            \multirow{7}{*}{\makecell[l]{Maize\\(799)}} & Healthy & 100 & 12.52 \\
             & Corn leaf blight & 200 & 25.03 \\
             & Maize streak disease & 99 & 12.39 \\
             & Common rust & 100 & 12.52 \\
             & Eyespot & 100 & 12.52 \\
             & Bacterial leaf streak & 100 & 12.52 \\
             & Gray leaf spot & 100 & 12.52 \\
            \midrule
            \multirow{4}{*}{\makecell[l]{Mandarin\\(1{,}917)}} & China Mishti & 511 & 26.66 \\
             & Darjeeling & 500 & 26.08 \\
             & Mandarin & 540 & 28.17 \\
             & Nagpuri & 366 & 19.09 \\
            \bottomrule
        \end{tabular}\hfill
        \begin{tabular}[t]{@{}l l r r@{}}
            \toprule
            \textbf{Dataset} & \textbf{Class} & \textbf{Images} & \makecell[r]{\textbf{Share}\\\textbf{(\%)}} \\
            \midrule
            \multirow{6}{*}{\makecell[l]{Durian\\(2{,}595)}} & Healthy & 484 & 18.65 \\
             & Algal leaf spot & 462 & 17.80 \\
             & \textit{Colletotrichum} & 400 & 15.41 \\
             & Leaf blight & 440 & 16.96 \\
             & \textit{Phomopsis} & 411 & 15.84 \\
             & \textit{Rhizoctonia} & 398 & 15.34 \\
            \midrule
            \multirow{3}{*}{\makecell[l]{PriBeL\\(1{,}800)}} & Healthy & 669 & 37.17 \\
             & Diseased & 509 & 28.28 \\
             & Dried & 622 & 34.56 \\
            \midrule
            \multirow{5}{*}{\makecell[l]{Cotton\\(1{,}373)}} & Healthy leaf & 333 & 24.25 \\
             & Alternaria leaf spot & 173 & 12.60 \\
             & Bacterial blight & 218 & 15.88 \\
             & Fusarium wilt & 337 & 24.54 \\
             & Verticillium wilt & 312 & 22.72 \\
            \midrule
            \multirow{6}{*}{\makecell[l]{BDMANGO\\(837)}} & Amrapali & 120 & 14.34 \\
             & Banana & 167 & 19.95 \\
             & Chaunsa & 150 & 17.92 \\
             & Fazli & 160 & 19.12 \\
             & Haribhanga & 120 & 14.34 \\
             & Himsagar & 120 & 14.34 \\
            \midrule
            \multirow{7}{*}{\makecell[l]{Potato\\(3{,}076)}} & Healthy & 201 & 6.53 \\
             & Bacteria & 569 & 18.50 \\
             & Fungi & 748 & 24.32 \\
             & Nematode & 68 & 2.21 \\
             & Pest & 611 & 19.86 \\
             & \textit{Phytophthora} & 347 & 11.28 \\
             & Virus & 532 & 17.30 \\
            \midrule
            \multirow{4}{*}{\makecell[l]{AgMMU$^\dagger$\\(609)}} & Disease & 140 & 22.99 \\
             & Insect/pest & 144 & 23.65 \\
             & Species & 146 & 23.97 \\
             & Symptom & 179 & 29.39 \\
            \midrule
            \multirow{4}{*}{\makecell[l]{AD\\(502)}} & Healthy & 104 & 20.72 \\
             & Bacterial spot & 96 & 19.12 \\
             & Early blight & 11 & 2.19 \\
             & Mosaic virus & 291 & 57.97 \\
            \bottomrule
        \end{tabular}
\end{table}

The benchmarks differ considerably in class balance (Table~\ref{tab:benchmark_details}). Grape, Mandarin, Durian, PriBeL, BDMANGO, and AgMMU are close to balanced, with the largest class at most 1.48 times the size of the smallest. Cotton, Lemon, and Maize are moderately imbalanced (ratios of 1.95--2.10), and Lychee (5.11), Potato (11.00), and AD (26.45) are strongly imbalanced: Potato contains only 68 nematode images (2.21\%) against 748 fungal images (24.32\%), and AD only 11 early blight images (2.19\%) against 291 mosaic virus images (57.97\%). On these imbalanced datasets, scores averaged over images are dominated by the majority classes, so a high score does not guarantee good performance on the rarest classes.

The datasets also differ in how the images were captured. Grape, Lemon, Lychee, Durian, Cotton, and Potato were photographed on site in vineyards, orchards, farms, or gardens, and the AgMMU images were taken by growers. PriBeL combines field images with images taken under controlled conditions, and the Maize images show single leaves on a uniform white background, photographed outdoors under natural light. BDMANGO leaves were photographed on a white background, and the AD images were taken in a commercial greenhouse. Finally, Mandarin and BDMANGO are labeled by cultivar rather than by disease, so on these two datasets retrieval tests the recognition of fine-grained differences in leaf morphology rather than of disease symptoms.

\FloatBarrier

\bibliographystyle{elsarticle-num}

\section{Example LeafMD Captions}
\label{app:captions}

Each LeafMD image is paired with a diagnostic caption that names the crop, the disease or health state and its causal pathogen, the primary symptoms and their shape, the progression from early to late stage, and, where applicable, structural changes of the leaf (Section~\ref{sec:leafmd}). Two captions from the public release are reproduced verbatim below, one for a diseased leaf and one for a healthy leaf. Healthy-leaf captions are much shorter because they contain no symptom description, which produces the two caption-length distributions in Figure~\ref{fig:leafmd}a.

\noindent\textbf{Coffee, leaf rust.} ``A normal image of a Coffee leaf infected with Rust (caused by the fungal: \textit{Hemileia vastatrix}). The primary symptoms include Irregular yellow, orange powdery lesions, spots, larger brown lesions, appearing as Oval shapes. Disease progression is distinct: initially, Initial lesions appear mostly on lower leaves, often at leaf edges or tips. Spots are yellowish and isolated. However, as the infection matures, Lesions expand and coalesce. Centers dry and turn brown. Infection progresses upward, causing premature leaf drop and long, bare branches.''

\noindent\textbf{Grape, healthy.} ``A normal image of a Grape healthy leaf, appearing as Circle shapes.''
\bibliography{bib1}

\end{document}